\documentclass[a4paper,fleqn]{cas-dc}

\usepackage[numbers]{natbib}
\usepackage[utf8]{inputenc}
\usepackage[english]{babel}
\usepackage{enumitem}
\usepackage{amsmath} 
\usepackage{amssymb}
\usepackage{mwe} 
\usepackage{multirow}
\usepackage{svg}
\usepackage{algorithm}
\usepackage{algpseudocode}
\usepackage{comment}
\usepackage{hyperref}
\usepackage{graphicx}
\usepackage{xcolor}
\usepackage{makecell}
\usepackage[colorinlistoftodos]{todonotes}
\usepackage{booktabs}
\usepackage{ulem} 
\def\tsc#1{\csdef{#1}{\textsc{\lowercase{#1}}\xspace}}
\tsc{WGM}
\tsc{QE}
\tsc{EP}
\tsc{PMS}
\tsc{BEC}
\tsc{DE}

\newcommand{\FE}{F_E}                    
\newcommand{\FD}{F_D}                    
\newcommand{\FEt}{\tilde{F}_E}           
\newcommand{\As}{A_s}                    
\newcommand{\Ac}{A_c}                    
\newcommand{\davg}{d_{\mathrm{avg}}}     
\newcommand{\dmax}{d_{\mathrm{max}}}     
\DeclareMathOperator{\Concat}{Concat}
\DeclareMathOperator{\Stack}{Stack}
\DeclareMathOperator{\Std}{Std}
\DeclareMathOperator{\Up}{Up}
\DeclareMathOperator{\Pool}{Pool}
\DeclareMathOperator{\Conv}{Conv}
\DeclareMathOperator{\Convone}{Conv1D}
\DeclareMathOperator{\Mean}{Mean}
\DeclareMathOperator{\MaxOp}{Max}
\DeclareMathOperator{\DGCA}{DGCA}

\begin{document}
\let\WriteBookmarks\relax
\def\floatpagepagefraction{1}
\def\textpagefraction{.001}
\shorttitle{A Lightweight Decoder-Guided Coupled Attention U-Net for Curvilinear Structure Segmentation}
\shortauthors{S.M. Sid'El Moctar, H. Bouvrais}

\title [mode = title]{A Lightweight Decoder-Guided Coupled Attention U-Net for Curvilinear Structure Segmentation}                      

\author[1]{Sidi Mohamed {Sid'El Moctar}}
\cormark[1]
\ead{sidimohamed.sidelmoctar@univ-rennes.fr}

\author[1]{Hélène Bouvrais}
\affiliation[1]{organization={CNRS, Univ. Rennes, IGDR (Institut de Génétique et Dévelopement de Rennes), UMR6290},
            city={35000 Rennes},
            country={France}}
\cormark[1]
\ead{helene.bouvrais@univ-rennes.fr}

\begin{abstract}
Curvilinear structures such as vessels, nerves and cytoskeletal filaments are challenging to segment due to their thin, elongated shapes and substantial variations in scale and appearance. This challenge is further complicated by image noise and the limited availability of annotated data. Recent convolutional, Transformer-based, diffusion, and foundation-model approaches have improved segmentation performance, but often rely on larger models or computationally demanding inference procedures. Moreover, most models are specialized for specific structures, such as blood vessels, limiting their generalization. 
We present DGCA-UNet, a lightweight encoder--decoder generalist network for 2D curvilinear structure segmentation. The model combines compact residual blocks with a decoder-guided coupled attention (DGCA) module on the skip connections. DGCA leverages decoder information to estimate spatial saliency, reuses this saliency to compute channel statistics, and employs an identity-preserving gate that leaves the skip pathway unchanged at initialization. This architecture preserves multi-scale spatial information and filters relevant information, while introducing only a small parameter overhead. We evaluate DGCA-UNet on retinal blood vessel, nerve fiber, coronary artery, and microtubule images, including noisy or low-contrast fluorescence microscopy images with limited data. Across these heterogeneous datasets, DGCA-UNet achieves competitive or leading segmentation performance with only 0.245 million parameters, requiring substantially fewer parameters and less computation than larger models. Our results demonstrate that a compact attention mechanism, which is decoder-guided and couples spatial and channel attention, can effectively improve skip-feature selection across different curvilinear structures and imaging conditions, providing an efficient alternative for resource-constrained biomedical image segmentation.
\end{abstract}


\maketitle

\section{Introduction}

Curvilinear structures are ubiquitous in biomedical images. Examples include blood vessels, nerve fibers, cerebral vasculature, and cytoskeletal filaments. These structures are thin, elongated, and often branched, and their geometry is critical for biological interpretation and medical diagnosis through quantitative analysis. For example, in retinal imaging, vessel width, branching, and tortuosity are key indicators for cardiovascular disease risk assessment \cite{cheung2021deep}. In cellular microscopy, segmentation of microtubule networks supports the study of their organization and dynamics \cite{huang2022microtubule, ozdemir2021automated}.
Similarly, investigations of nerve fibers and other filamentous structures provide meaningful biological insights \cite{ferdousi2021diagnosis}.
However, curvilinear structure segmentation is challenging due to several factors: the foreground
occupies only a small fraction of the image, structure width varies widely, and contrast is often weak. Additional difficulties arise from noise, uneven illumination, imaging artifacts, and nearby structures, which complicate the separation of foreground and background pixels. Small errors can break thin branches or alter connectivity, compromising the accuracy of quantitative analysis. While region-overlap measures such as Dice are useful, they do not capture topology quality. In contrast, topology-aware measures like clDice and connectivity are more appropriate for filamentous structures \cite{reinke2024understanding}. Similarly, metrics accounting for foreground-background imbalance (e.g., MCC and AUC-PR) are also relevant for evaluation \cite{saito2015precision}. This calls for a quantitative analysis of performance that includes all these complementary metrics. 

Early approaches for segmenting curvilinear structures relied on handcrafted filters that explicitly model tubular or elongated patterns. For example, Hessian-based vesselness methods identify local structures with tubular characteristics \cite{frangi1998multiscale}, while matched filters detect vessels using directional kernels \cite{chaudhuri1989detection}. Although these methods are interpretable and training-data-free, their performance depends on scale and threshold selection and may vary across imaging conditions.

With the advent of deep learning in the 2010s, driven by improvements in  computational power, it became the dominant approach for this task. In particular, U-Net
introduced the encoder--decoder framework with skip connections to
combine semantic and fine-scale information \cite{ronneberger2015unet}.
Many variants followed, including models designed for specific anatomical targets such as retinal blood vessels \cite{liu2025deep}, corneal nerves \cite{barcelo2026applications}, or coronary arteries \cite{kaba2023application}. Among the architectures used for benchmarking, UNet++ replaces plain skip connections with nested dense connections \cite{zhou2018unet}; Attention U-Net adds attention gates that use decoder features to select relevant encoder features
\cite{oktay2018attention}; DRIU uses a unified deep Convolutional Neural Network (CNN) to jointly segment retinal vessels and the optic disc \cite{maninis2016deep}; IterNet refines
vessel maps iteratively from an initial U-Net prediction, which improves
the continuity of thin vessels \cite{Li2020IterNet}; MLA-Net combines
multi-level attention with feature fusion to enhance hierarchical
representations \cite{yuan2021multi}; CS$^{2}$Net integrates spatial
and channel attention inspired by self-attention mechanisms
\cite{mou2021cs2net}; LIOT introduces a local implicit
orientation-aware operator for curvilinear structures
\cite{shi2022local}; GT\_DLA combines a global transformer, dual local
attention, and deep-shallow hierarchical fusion
\cite{li2022global}; FRD-Net adopts full-resolution dilated convolutions
with multi-scale fusion to preserve thin vessels
\cite{huang2024frd}; ODoS extends IterNet with an oriented stick-filter derivative, encoding inputs as four-channel representation (appearance, contrast, orientation) to better capture thin and uneven curvilinear objects \cite{peng2023curvilinear}. 

These CNN-based models have continually improved performance in segmenting vessels, but they still face four key limitations: (1) the local nature of convolution makes it hard to capture long-range dependencies, which can break the global continuity of vascular trees; (2) the static interaction between encoder and decoder limits the reconstruction of very thin branches; (3) these models typically require between 2 and 35 million (M)  parameters, demanding high GPU computational resources; and (4) most models are designed for specific curvilinear structures, raising concerns about their generalization.

To address  some of these limitations, alternative approaches have been proposed. Transformer-based architectures (e.g., Swin-Unet, UCTransNet, UTNet, Mask2Former, BiFormer, and TransUnet) use self-attention to capture long-range dependencies, but at the cost of a large number of parameters \cite{cao2022swinunet,chen2024transunet, wang2022uctransnet, gao2021utnet, cheng2022masked, zhu2023biformer}. Recently, state-space models have drawn attention as a computationally efficient alternative to self-attention. Mamba is a representative example: it models long-range dependencies in linear time instead of quadratic time \cite{gu2023mamba}. This idea has been adapted to vision tasks \cite{zhu2024vision,ruan2024vm}. For instance, VMamba applies selective scanning to images \cite{liu2024vmamba}, H-vmunet uses high-order and local 2D scans for retinal vessel segmentation \cite{wu2025h}, and PHC-MAMBA combines parallel hybrid scanning with channel and spatial attention for curvilinear structures \cite{tian2026parallel}. These models capture more global context than plain CNNs. However, on small datasets with thin and sparse structures, the performance gain is not always proportional to the model size, and the scanning strategy can still miss fine local details.

The efficiency problem (dataset vs. model sizes) is particularly acute for curvilinear structures. In practice, most available datasets contain only a few tens of annotated images, and the target structures are sparse and visually variable. In this setting, increasing the model size does not automatically improve segmentation quality. To address this, lightweight methods have been designed. Two that successfully segment retinal vessels are SA-Unetv2~\citep{guo2026sa}, with 0.26M parameters, and RetinaLiteNet~\citep{mehmood2024retinalitenet}, with 0.066M. Besides, PCT-Net (0.17M) has been developed for corneal nerve segmentation \citep{liu2025lightweight}. However, the modules of these lightweight models may be tailored to one structure or imaging modality, so their results do not tell us whether a compact architecture can generalize to other curvilinear structures and imaging conditions. Self-supervised learning has also been explored: FreeCOS leverages fractal representations together with unlabeled images to learn structural and topological characteristics without dense annotations, improving curvilinear structure segmentation with limited labels \cite{shi2023freecos}.

To address whether a compact model that does not rely on a large set of task-specific modules can succeed in segmenting various types of 2D curvilinear structures, we propose DGCA-UNet, a parameter-efficient encoder-decoder network built from a compact residual backbone and a single skip-attention mechanism. The proposed Decoder-Guided Coupled Attention (DGCA) module leverages decoder features to estimate a spatial saliency map, reuses this map to compute channel statistics focused on the foreground, and applies an identity-preserving gate so that attention does not disturb the backbone at initialization. This design combines spatial and channel selection while adding only a few parameters per skip connection, resulting in a lightweight model of 0.245M parameters.

Several attention mechanisms relate to DGCA but differ in how attention is guided, how spatial and channel information interact, and where attention is integrated within the network. Attention U-Net gates skip connections spatially at multiple scales using decoder features but lacks channel modeling \cite{oktay2018attention}. CBAM applies sequentially channel and spatial attention via global average and max pooling, without decoder guidance \cite{woo2018cbam}. ECA performs channel recalibration only, using 1D convolutions on global average-pooled channel descriptors to capture local cross-channel interactions \cite{wang2020eca}. For curvilinear structures, CS$^2$-Net combines parallel spatial and channel self-attention between the encoder and decoder \cite{mou2021cs2net}. DAANet merges position and channel attention to capture spatial and inter-channel dependencies for retinal vessel segmentation, but does not use decoder-derived spatial attention cues to guide channel selection \cite{liang2022fusion}. SA-UNetv2 injects cross-scale spatial attention into all skip connections using encoder and decoder features but omits a subsequent channel-attention stage \cite{guo2026sa}. UCTransNet exploits decoder information for channel-wise cross-attention in the encoder but does not link channel selection to spatial attention responses \cite{wang2022uctransnet}.

Overall, DGCA differs from these approaches through the explicit coupling of spatial and channel attention within decoder-guided skip refinement. First, decoder features guide spatial attention before feature fusion, allowing the gating mechanism to incorporate semantic context from the decoding pathway. Second, the spatial attention logits are reused through softmax weighting to compute channel descriptors. Consequently, channel selection is conditioned on decoder-identified spatial regions rather than on global descriptors computed uniformly across all spatial positions. This explicit information transfer couples spatial localization and channel selection in a single attention mechanism.

We train the same DGCA-UNet framework on datasets from diverse curvilinear structures and imaging conditions, including retinal fundus or fluorescence microscopy images with strong noise and small datasets (fewer than 50 images). Beyond segmentation accuracy, we report model size, computational cost, inference time, and the effect of each DGCA component. Avoiding the trend toward increased model complexity, we instead aim for a compact and task-agnostic architecture and investigate whether it can serve as a practical alternative to much larger segmentation models.
Overall, the main contributions of this work are:
\begin{itemize}
\item A lightweight architecture for 2D curvilinear structure segmentation that uses a small channel budget and avoids task-specific branches or input prompts.
\item Decoder-Guided Coupled Attention (DGCA), which combines decoder-guided spatial saliency, saliency-weighted channel pooling, and a zero-initialized identity-preserving gate within a lightweight skip-attention module.
\item An evaluation of the same architecture across diverse curvilinear structures (retinal vessels, nerve fibers, arteries, and microtubules) and heterogeneous imaging conditions (noisy or low-contrast fluorescence microscopy data or retinal fundus images) with limited training data.
\item Quantitative comparisons and ablations covering segmentation quality, topology, model size, computation, and inference time to examine the accuracy--efficiency trade-off of DGCA-UNet.
\end{itemize}

\section{Methodology}
\label{sec:method}
 
\subsection{Network Architecture}
\label{sec:overview}
 
\begin{figure*}[t]
    \centering
    \includegraphics[width=\linewidth]{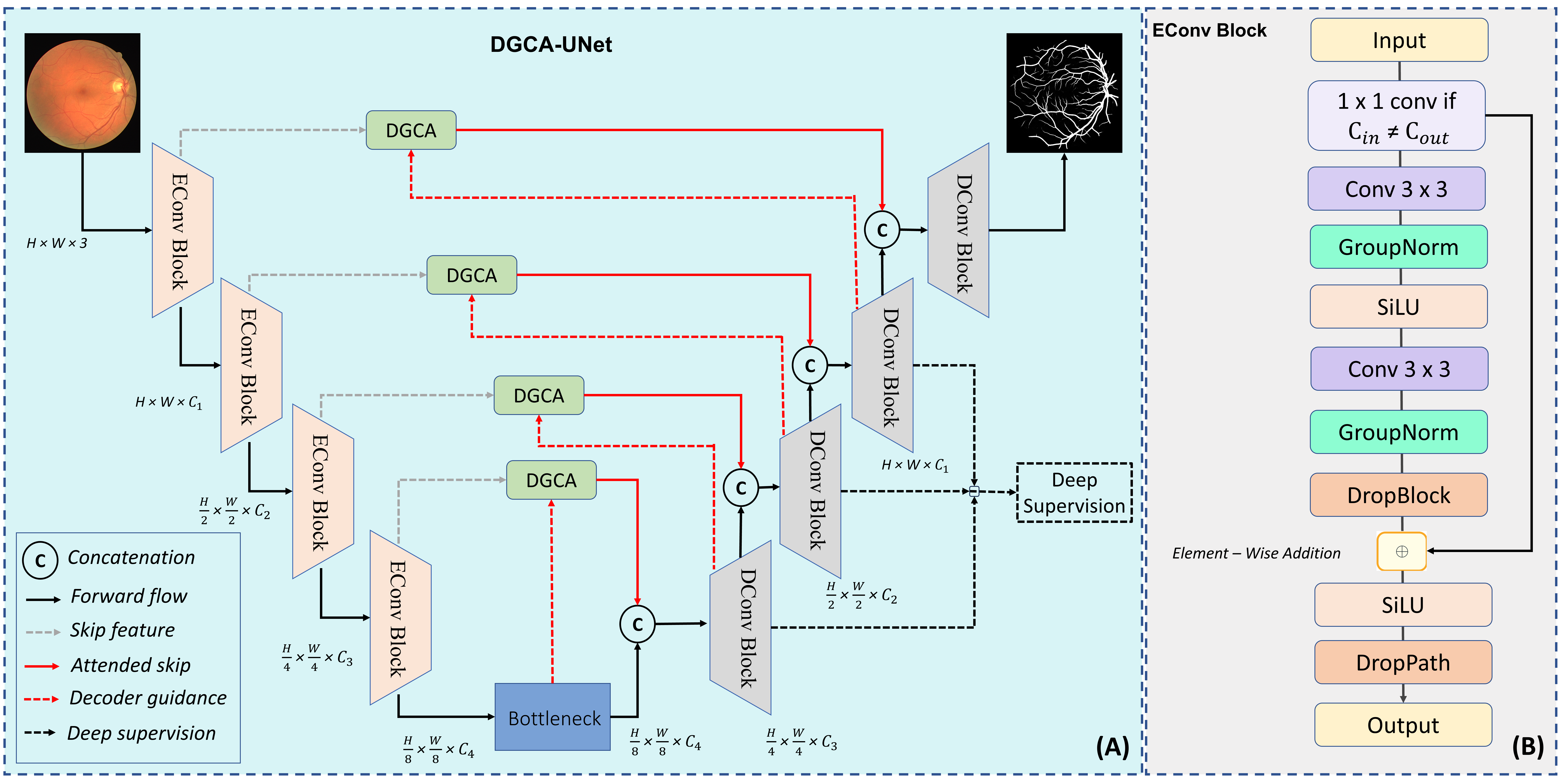}
    \caption{(A): An overview of the proposed DGCA-UNet. (B): The encoder block}
    \label{fig:architecture}
\end{figure*}

DGCA-UNet is a lightweight fully convolutional encoder--decoder network designed for curvilinear structure segmentation (Figure \ref{fig:architecture}A). The model contains a convolutional stem, four encoder stages (Figure \ref{fig:architecture}B), a bottleneck, four decoder stages (Figure \ref{fig:DGCA}B), and a single $1\times1$ output head. The encoder channel widths are $(16,32,40,48)$, resulting in approximately $0.245$M trainable parameters in the current implementation. During training, auxiliary $1\times1$ heads are attached to the decoder outputs at levels 2, 3, and 4 for deep supervision (Section~\ref{sec:loss}); these heads are discarded at inference and do not contribute to the reported parameter count.

The encoder progressively reduces the spatial resolution using $2\times2$ max pooling. Let $\FE^{(i)}$ denote the feature map at encoder level $i$. The first stage operates at the input resolution, while the following stages operate at $1/2$, $1/4$, and $1/8$ resolution:
\begin{equation}
\FE^{(1)}=\mathcal{R}_1(x),
\qquad
\FE^{(i)}=\mathcal{R}_i\!\left(\Pool\big(\FE^{(i-1)}\big)\right),
\quad i=2,3,4,
\label{eq:encoder}
\end{equation}
where $\mathcal{R}_i$ is the residual block at encoder level $i$ described in Section~\ref{sec:block}, and $x$ the input image. A fourth pooling operation produces the bottleneck representation at $1/16$ resolution, $\FD^{(5)}=\mathcal{B}\!\left(\Pool\big(\FE^{(4)}\big)\right)$, where $\mathcal{B}$ is the bottleneck block.
 
The decoder is symmetric to the encoder. At each level $i$, the deeper decoder feature $\FD^{(i+1)}$ is upsampled and fused with the corresponding encoder feature through a skip connection. DGCA, further described in section \ref{sec:dgca}, is applied to the skip feature before fusion and returns the recalibrated feature $\FEt^{(i)}$:
\begin{equation}
\begin{aligned}
\FEt^{(i)} &= \DGCA_i\!\left(\FE^{(i)},\,\FD^{(i+1)}\right),\\
\FD^{(i)} &=
\mathcal{R}'_i\!\left(
\Concat\!\left[
\Up\big(\FD^{(i+1)}\big),\,
\FEt^{(i)}
\right]
\right),
\qquad i=4,3,2,1,
\end{aligned}
\label{eq:decoder}
\end{equation}
where $\mathcal{R}'_i$ is the Conv block of the decoder (a residual block as in Section~\ref{sec:block}) and $\Up(\cdot)$ is bilinear upsampling, which avoids additional parameters.
 
The main design objective is to keep the backbone compact while using the decoder to refine the high-resolution information delivered by the skip connections. This is particularly relevant for thin structures, for which removing the skip connections would discard fine spatial information, whereas using the raw skip features may also introduce strong background responses.
 
\subsection{Residual Block}
\label{sec:block}
 
Each residual block follows a standard residual design with two $3\times3$ convolutions, GroupNorm, and SiLU activation. When the input and output channels differ, a $1\times1$ projection is used on the residual branch:
 
\begin{equation}
\mathbf{x}_{p} =
\begin{cases}
\mathbf{x}, & C_{\mathrm{in}} = C_{\mathrm{out}}, \\
\mathbf{W}_{p} * \mathbf{x}, & C_{\mathrm{in}} \neq C_{\mathrm{out}}.
\end{cases}
\end{equation}
 
The transformed feature is then added to the shortcut, followed by the regularization operations used in the implementation. DropBlock removes contiguous regions of feature maps~\cite{ghiasi2018dropblock}, while stochastic depth (DropPath) randomly drops residual transformations during training (drop path rate $0.05$) ~\cite{huang2016deep}.
These components provide a compact and regularized backbone for training from scratch on small biomedical datasets. They are not intended as separate task-specific contributions; the principal architectural contribution is the DGCA module.
 
\subsection{Decoder-Guided Coupled Attention}
\label{sec:dgca}

\begin{figure*}[t]
    \centering
    \includegraphics[width=0.99\linewidth]{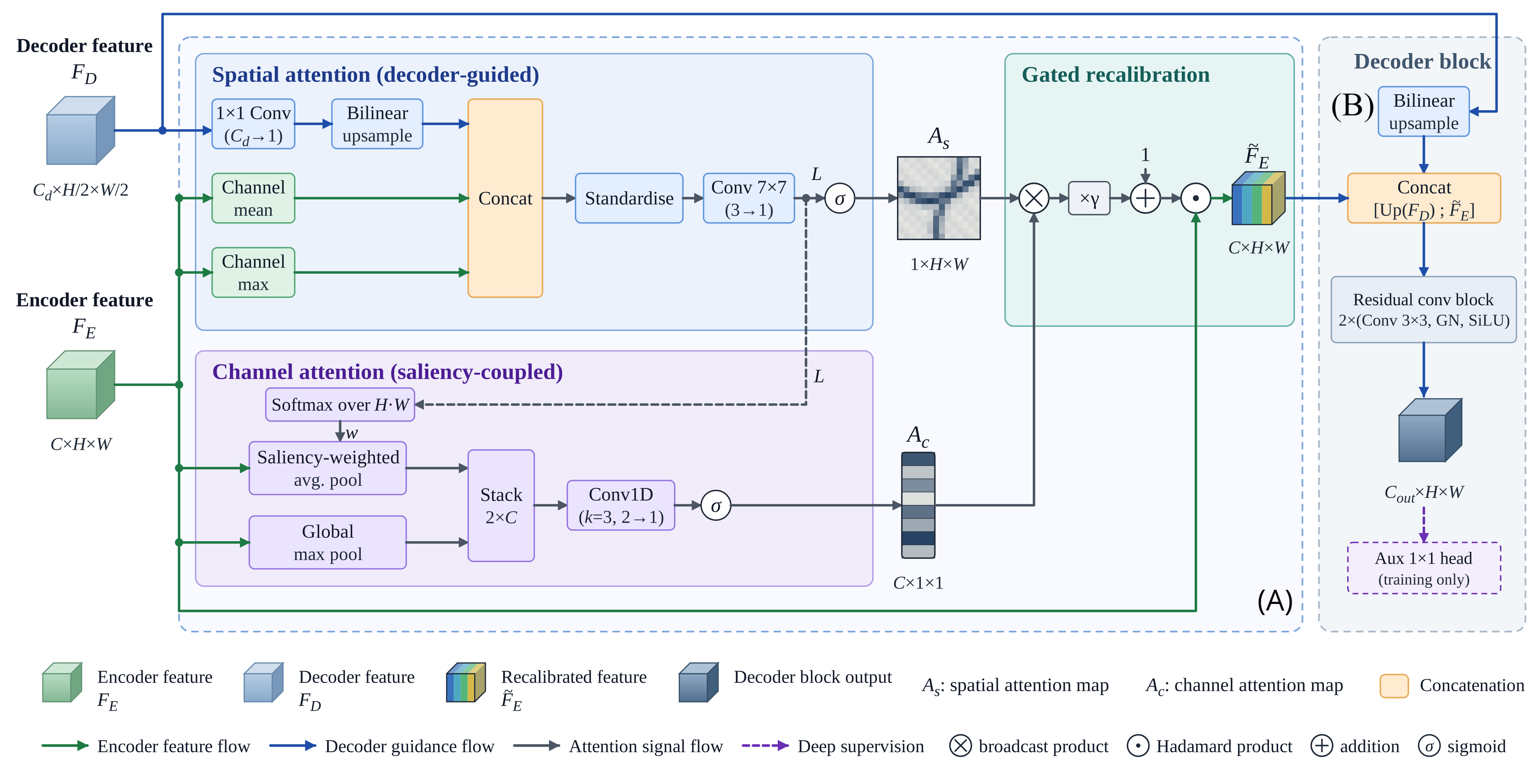}
    \caption{Detailed view of (A) the DGCA module and (B) the decoder block in which it is embedded. The encoder skip feature (level $i$) and the coarser decoder feature (level $i+1$) feed (blue) a decoder-guided spatial attention branch; (purple) a saliency-coupled channel attention branch; and (green) a gated recalibration module.}
    \label{fig:DGCA}
\end{figure*}

The main contribution of DGCA is to improve the information passed through the skip connections without introducing a large attention module. The design is based on three observations. First, high-resolution skip features from encoder contain the spatial detail required to recover thin structures, but they also contain background responses. Second, channel statistics computed by global pooling may be dominated by this background. Third, the decoder already contains higher-level contextual information that can help identify regions likely to contain the target structure. 
 
DGCA therefore couples spatial and channel attention instead of computing them independently. It consists of three successive steps (Figure~\ref{fig:DGCA}A): (1) spatial attention (decoder-guided), (2) channel attention (saliency-coupled), and (3) gated recalibration. Given an encoder skip feature $\FE\in\mathbb{R}^{C\times H\times W}$ and a decoder feature $\FD\in\mathbb{R}^{C_d\times H/2\times W/2}$ at a coarser resolution, the three steps are defined as follows.
 
\paragraph{Spatial attention (decoder-guided):}
The module shown in Figure~\ref{fig:DGCA}A (blue) first constructs a small set of spatial cues:
\begin{equation}
Z=
\Concat
\left[
\Mean_c(\FE),\,
\MaxOp_c(\FE),\,
\Up\big(\Conv_{1\times1}(\FD)\big)
\right],
\label{eq:cues}
\end{equation}
where $\Conv_{1\times1}$ is a $1\times1$ projection of the decoder feature to one channel, applied at the decoder resolution before bilinear upsampling to $H\times W$.

The channel mean and maximum provide complementary local summaries of the encoder feature. The decoder projection adds a coarse semantic cue that is unavailable from the skip feature alone. The three cues are standardized over the spatial dimensions and passed through a $7\times7$ convolution to obtain a spatial logit map $L$, from which the spatial attention map $\As$ is derived:
\begin{equation}
L = \Conv_{7\times7}
\left(
\Std(Z)
\right),
\qquad
\As=\sigma(L)\in\mathbb{R}^{1\times H\times W}.
\label{eq:spatialattention}
\end{equation}
 
The decoder guidance is therefore used only to estimate where the relevant structure is likely to be located. This keeps the guidance inexpensive while allowing the attention to use both fine-scale encoder information and coarse decoder context.
 
\paragraph{Channel attention (saliency-coupled):}
Instead of computing the channel descriptor using standard global average pooling, DGCA reuses the spatial logit maps $L$ to weight the encoder feature (Figure~\ref{fig:DGCA}A, purple). Specifically, a softmax over the $H\!\cdot\! W$ spatial positions gives the pooling weights $w$, and the saliency-weighted average descriptor is
\begin{equation}
w_u=
\frac{\exp(L_u)}
{\sum_{v}\exp(L_v)},
\qquad
\davg[c] = \sum_u w_u\, \FE[c,u],
\label{eq:coupledpool}
\end{equation}
where $u,v$ index the spatial positions and $c$ the channels. A maximum descriptor is computed in the standard way (global max pool):
\begin{equation}
\dmax[c] = \max_u \FE[c,u].
\label{eq:maxpool}
\end{equation}
 
The two descriptors are stacked into a $2\times C$ tensor and processed by a lightweight one-dimensional convolution along the channel axis, following the local cross-channel interaction used in ECA-style attention~\cite{wang2020eca}. Each output channel is computed from its $k$ nearest neighbors in the channel dimension, where $k$ is the kernel size of this 1D convolution (fixed to $k=3$ in our implementation):
\begin{equation}
\Ac=
\sigma
\left(
\Convone_{k=3}
\left[
\Stack\left(\davg,\,\dmax\right)
\right]
\right)\in\mathbb{R}^{C\times 1\times 1}.
\label{eq:channelattention}
\end{equation}
 
This coupling is an important difference from conventional channel--spatial attention. The channel descriptor is not obtained from the entire image equally; instead, its average component is dominated by locations selected by the spatial attention. For sparse curvilinear structures, this reduces the influence of background pixels while retaining the strongest channel responses through the maximum descriptor.
 
\paragraph{Gated recalibration:}
The spatial and channel attention maps ($A_s$ and $A_c$) are combined by a broadcast product, scaled by a learnable scalar $\gamma$, and used to recalibrate the skip feature through a residual (identity-preserving) gate (Figure~\ref{fig:DGCA}A, green):
\begin{equation}
\FEt=
\FE\odot
\left(
1
+
\gamma\,\As\otimes\Ac
\right),
\label{eq:gate}
\end{equation}
where $\otimes$ denotes the broadcast product, $\odot$ is the element-wise product, and $\gamma$ is initialized to zero.
 
This formulation is deliberately different from directly multiplying the encoder feature by an attention map. Since $\gamma=0$ at initialization, DGCA starts as $\FEt=\FE$, so the attention module does not initially suppress or amplify the backbone features. Additionally, the $7\times7$ spatial convolution is zero-initialized, so the spatial logits start at zero; combined with $\gamma=0$, DGCA reduces exactly to the identity at initialization. The attention contribution is introduced progressively during training as $\gamma$ is optimized. This identity-preserving initialization is particularly useful when DGCA is inserted into an otherwise stable lightweight backbone. The recalibrated feature $\FEt$ is then concatenated with $\Up(\FD)$ and passed to the Conv block (Eq.~\ref{eq:decoder}).

DGCA does not use fully connected layers or channel-reduction bottlenecks. Each attended skip requires only a $1\times1$ decoder projection ($C_d$ parameters), a single $7\times7$ spatial convolution ($3\cdot 49+1=148$ parameters), a $3$-tap channel convolution ($2\cdot 3+1=7$ parameters), and one scalar gate $\gamma$. With encoder widths $(16,32,40,48)$, this corresponds to between $188$ and $204$ parameters per DGCA module, i.e.\ $792$ parameters for the four decoder stages. Thus, the coupling mechanism adds only a negligible parameter overhead while modifying the information flow through the skip connections.
 
Overall, DGCA provides three complementary advantages: (i) decoder guidance introduces contextual information into spatial attention; (ii) saliency-weighted pooling makes the channel descriptor more focused on likely foreground regions; and (iii) the zero-initialized gated recalibration preserves the original skip pathway at initialization. These properties are designed for curvilinear structures, where foreground occupancy is low and thin structures can be easily overwhelmed by background responses.

\subsection{Loss Function}
\label{sec:loss}
 
The segmentation objective combines weighted binary cross-entropy and soft Dice losses:
\begin{equation}
\mathcal{L} = 0.5\,\mathcal{L}_{\mathrm{BCE}}
+
0.5\,\mathcal{L}_{\mathrm{Dice}}.
\label{eq:loss}
\end{equation}
 
The weighted binary cross-entropy loss follows the standard formulation:
\begin{equation}
\mathcal{L}_{\mathrm{BCE}} = -\frac{1}{N}
\sum_{i=1}^{N}
\left[
\beta y_i\log\hat{y}_i
+
(1-y_i)\log(1-\hat{y}_i)
\right],
\label{eq:bce}
\end{equation}
where $\beta=2$ is the positive-class weight, $y_i$ and $\hat{y}_i$ the ground-truth and predicted values at pixel i. The soft Dice loss is:
\begin{equation}
\mathcal{L}_{\mathrm{Dice}} = 1-
\frac{
2\sum_i\hat{y}_i y_i+\epsilon
}{
\sum_i\hat{y}_i+\sum_i y_i+\epsilon
},
\qquad \epsilon=1.
\label{eq:dice}
\end{equation}
 
During training, deep supervision is applied to the intermediate decoder outputs $d_2,d_3,d_4$ (Figure \ref{fig:architecture}A) \cite{lee2015deeply}. The total training objective is a combination of the final output layer loss ($\mathcal{L}_{\mathrm{f}}$) and intermediate supervision loss:
\begin{equation}
\mathcal{L}_{\mathrm{total}}
= \mathcal{L}_{\mathrm{f}}
+ 0.4\,\mathcal{L}(d_2)
+ 0.2\,\mathcal{L}(d_3)
+ 0.1\,\mathcal{L}(d_4),
\label{eq:total_loss}
\end{equation}
with $\mathcal{L}(\cdot)$ denoting the same BCE+Dice combination and where each auxiliary logit map is bilinearly upsampled to the input resolution before the loss is evaluated. The auxiliary heads are used for training only and are removed at inference, so they add no cost to the deployed model.

\subsection{Training and Inference}
\label{sec:training}

DGCA-UNet is trained from scratch using AdamW with a learning rate of $5\times10^{-4}$ and weight decay of $5\times10^{-4}$. A 5-epoch linear warm-up is followed by a single cosine decay to $10^{-6}$. Gradients are clipped to a maximum norm of $1$. An exponential moving average (EMA) of the weights is maintained with decay $0.999$, and both the main and EMA models are evaluated; for each dataset, the checkpoint and the decision threshold are selected on the validation set only. Early stopping (patience $100$ epochs) is applied based on validation Dice.  Training uses horizontal and vertical flips, random rotations, elastic deformation, brightness perturbation, and contrast perturbation. At inference, the predicted probability map is averaged over the identity, horizontal-flip and vertical-flip passes before thresholding. The model is evaluated using segmentation, topology, and computational efficiency metrics. Segmentation performance is assessed using Dice, IoU, sensitivity (SE), precision (Prec), specificity (SP), accuracy (ACC), Matthews Correlation Coefficient (MCC), AUC-ROC (often written AUC for conciseness), and area under the precision-recall curve (AUC-PR) scores. Topological preservation is evaluated using metrics such as centerline Dice (clDice), connectivity, 95th Percentile Hausdorff Distance (HD95), and topology error. Computational efficiency is assessed in terms of trainable parameter count and FLOPs.

\subsection{Datasets}

We evaluate DGCA-UNet on six publicly available datasets spanning multiple imaging modalities and dimensionalities, encompassing different curvilinear structures. To accommodate variable-sized input images, we symmetrically pad each input to the nearest multiple of 16—the product of four downsampling stages—before processing. After the forward pass, the output is cropped back to the original size. A collate function handles batch-level padding to the maximum dimensions.

\textbf{MicReal\_FluoMT} \cite{cueff2025micreal_fluomt}: 49 fluorescence microscopy images (1032$\times$1032 pixels) of stained microtubules from \textit{C. elegans} embryos, acquired under multiple experimental conditions to promote microtubule morphological variability. Segmentation masks were generated via extended depth-of-field projection, orientation filtering, and Ilastik-based interactive machine learning. Split: 39 training, and 10 testing.

\textbf{DRIVE} \cite{staal2004ridge}: 40 color fundus images (565$\times$584 pixels) acquired with a Canon CR5 non-mydriatic camera at 45$^\circ$ field-of-view, comprising 33 lesion-free and 7 images with diabetic retinopathy. Official split: 20 training, 20 testing.

\textbf{CHASE\_DB1} \cite{owen2009measuring}: 28 color retinal images (999$\times$960 pixels) acquired from the right and left eyes of 14 children using a Nidek NM-200D fundus camera. Standard split: 20 training, 8 testing.

\textbf{STARE} \cite{hoover2000locating}: 20 color fundus images (700$\times$605 pixels) captured with a Topcon TRV-50 fundus camera at 35$^\circ$ field-of-view, including both normal and pathological cases. Split: 15 training, 5 testing.

\textbf{CORN-1} \citep{imedningbo}: 1,698 corneal confocal microscopy images (384$\times$384 pixels) of subbasal nerve fibers. Expert annotations were obtained using ImageJ. Split following \citep{liu2025lightweight}: 80\%/10\%/10\% training/validation/test.

\textbf{ARCADE} \citep{popov2024dataset}: 1500 X-ray angiography images (512$\times$512 pixels) of coronary arteries. Pixel-level annotations of the coronary arterial tree are provided based on the SYNTAX score protocol. Standard split: 1000 training, 200 validation, and 300 testing.

\section{Results and discussion}
\label{sec:results}

DGCA-UNet was trained from scratch on each dataset with the architecture and optimization settings described in Section~\ref{sec:training}; only the input resolution was adapted to each dataset. Tables~\ref{tab:micreal}--\ref{tab:arcade} compare it with general-purpose encoder--decoder networks, curvilinear-specific models, and recent Transformer- and state-space-based architectures. To enable broad benchmarking, we either trained these models under the same conditions as DGCA-UNet or used previously published results (indicated in table legends). For the latter, we considered only results from the same dataset split as in our experiments. 

\subsection{Microtubule segmentation}

MicReal\_FluoMT is one of the most demanding of the six benchmarks: microtubules are only a few pixels wide, the signal-to-noise ratio is low, filaments frequently cross and overlap, and only 39 images are available for training. As shown in Table~\ref{tab:micreal}, DGCA-UNet obtains notably the highest Dice ($0.7221$), MCC, AUC-PR, and clDice ($0.7453$). nnU-Net, a highly computationally demanding model (59.18M parameters), produces the most conservative predictions, with the highest precision, specificity, and accuracy, but its sensitivity is about 12 percentage points lower than that of DGCA-UNet ($0.6496$ vs.\ $0.7689$) and its clDice falls to $0.7017$. In a filament network, each missed segment breaks a structure that the annotation treats as continuous, so a sensitivity deficit of this size translates directly into a loss of centerline overlap. DGCA-UNet also achieves a lower HD95 than nnU-Net and its HD95 is reduced by 40--45\% compared to U-Net and U-Net++, indicating that the recovered pixels extend existing filaments rather than appearing as isolated responses in the background.

 The comparison with the two lightweight competitor models shows that DGCA-UNet outperforms both RetinaLiteNet and SA-UNetv2, which otherwise perform similarly, except on sensitivity and precision. RetinaLiteNet outperforms SA-UNetv2 on sensitivity, with a score nearly identical to that of DGCA-UNet: $0.7306$ (SA-UNetv2) < $0.7659$ (RetinaLiteNet) $\approx$ $0.7689$ (DGCA-UNet). In contrast, SA-UNetv2 outperforms RetinaLiteNet on precision, again close to DGCA-UNet: $0.6468$ (RetinaLiteNet) < $0.6826$ (DGCA-UNet) $\approx$ $0.6894$ (SA-UNetv2). Thus, DGCA-UNet provides the best balance between sensitivity and precision, consistent with its best MCC and AUC-PR scores. DGCA-UNet also raises Dice by about 2.3 and 1.8 percentage points compared to RetinaLiteNet and SA-UNetv2, respectively, and clDice by 1.6 and 2 percentage points. The additional true positives are thus obtained without additional false positives. Figure~\ref{fig:DGCA_curv} (top row) further highlights DGCA-UNet performance compared to those of RetinaLiteNet and SA-UNetv2. 
Overall, our lightweight model outperforms the studied models for microtubule segmentation when considering both overlap and topology fidelity.

\begin{table*}
\centering
\footnotesize
\setlength{\tabcolsep}{3pt}
\caption{Quantitative comparison of segmentation performance on the MicReal\_FluoMT dataset across eleven metrics. Best results are shown in bold; second-best results are underlined.}
\label{tab:micreal}
\begin{tabular}{llcccccccccccc}
\toprule
Method & Year & Dice & ACC & SP & SE & Prec & MCC & AUC & IoU & AUC-PR & clDice & HD95 \\
\midrule
U-Net~\cite{ronneberger2015unet} & 2015 & 0.6617 & 0.9411 & 0.9704 & 0.6434 & 0.6810 & 0.6297 & 0.9508 & 0.4944 & 0.7165 & 0.6889 & 13.32 \\
U-Net++~\cite{zhou2018unet} & 2018 & 0.7038 & \underline{0.9481} & \underline{0.9736} & 0.6886 & \underline{0.7197} & 0.6755 & 0.9473 & 0.5430 & 0.7444 & 0.6931 & 12.17 \\
nnU-Net~\cite{isensee2021nnu} & 2021 & 0.7040 & \textbf{0.9507} & \textbf{0.9811} & 0.6496 & \textbf{0.7722} & \underline{0.6813} & \underline{0.9666} & 0.5447 & \underline{0.7943} & 0.7017 & 7.53 \\
RetinaLiteNet~\citep{mehmood2024retinalitenet} & 2024 & 0.6987 & 0.9412 & 0.9592 & \underline{0.7659} & 0.6468 & 0.6707 & 0.9641 & 0.5382 & 0.7765 & \underline{0.7295} & \underline{5.56} \\
SA-UNetv2~\citep{guo2026sa} & 2026 & \underline{0.7041} & 0.9456 & 0.9668 & 0.7306 & 0.6894 & 0.6775 & 0.9660 & \underline{0.5449} & 0.7859 & 0.7247 & 6.93 \\
\textbf{Ours} & 2026 & \textbf{0.7221} & 0.9466 & 0.9642 & \textbf{0.7689} & 0.6826 & \textbf{0.6946} & \textbf{0.9693} & \textbf{0.5661} & \textbf{0.8030} & \textbf{0.7453} & \textbf{5.29} \\
\bottomrule
\end{tabular}%
\end{table*}

\subsection{Retinal blood vessel segmentation}

On the three fundus datasets (Tables~\ref{tab:stare}--\ref{tab:drive}), DGCA-UNet obtains the best Dice, MCC, and AUC. The size of the margin and the way it is obtained, however, differ from one dataset to another, and these differences are more informative than the ranking alone.

\begin{figure*}[t]
    \centering
    \includegraphics[width=0.999999\linewidth]{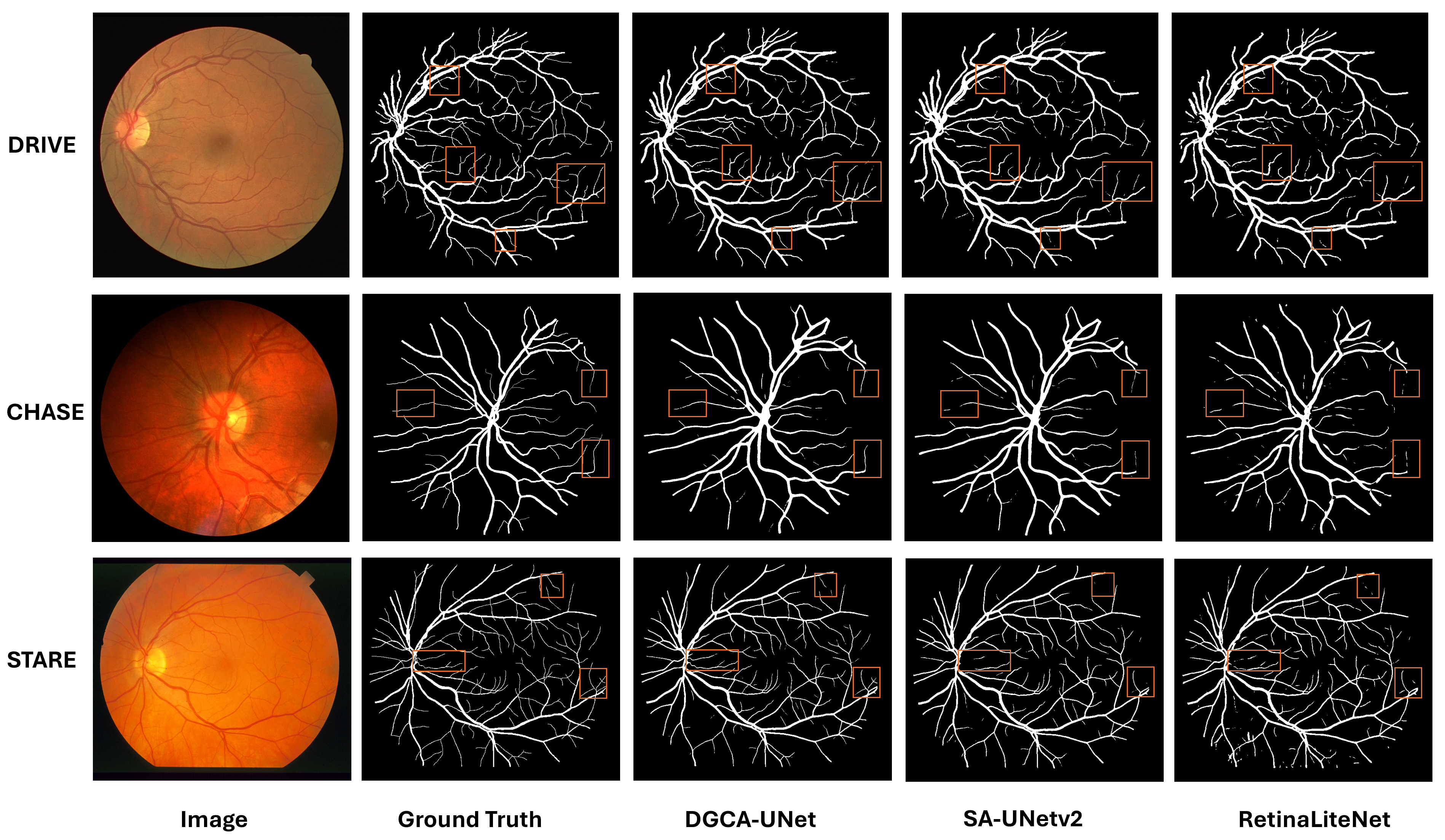}
    \caption{Qualitative comparison of segmentation results on retinal blood vessel datasets (DRIVE, CHASE\_DB1, and STARE).}
    \label{fig:DGCA_retinal}
\end{figure*}

On STARE, the three lightweight models (DGCA-UNet, RetinaLiteNet and SA-UNetv2) reach sensitivities above $0.91$, whereas all heavier models lie between $0.78$ and $0.83$ (Table~\ref{tab:stare}). Similarly, lightweight models achieve Dice and MCC scores above $0.847$ and $0.837$, respectively, while heavier models score between $0.76-0.83$ and $0.74-0.815$, respectively. Compared with SA-UNetv2, the second-best model, DGCA-UNet improves Dice from $0.8553$ to $0.8663$ and MCC from $0.8450$ to $0.8529$, while simultaneously improving both sensitivity and precision. These quantitative results are confirmed by visual inspection (bottom row of Figure ~\ref{fig:DGCA_retinal}). PHC-MAMBA and MLA-Net remain more precise, but at a sensitivity roughly ten percentage points lower than DGCA-UNet.

\begin{table*}[t]
\centering
 \caption{Quantitative comparison of segmentation performance on the STARE dataset across seven metrics. Best results are shown in bold; second-best results are underlined. $\dagger$ and $\ddagger$ indicate results taken from \cite{tian2026parallel} and \cite{peng2023curvilinear}.}
\label{tab:stare}
\small
\begin{tabular}{llccccccc}
\toprule
Method & Year & Dice & ACC & SP & SE & Prec & MCC & AUC \\
\midrule
U-Net~\cite{ronneberger2015unet} $\dagger$ & 2015 & 0.7654 & 0.9592 & 0.9734 & 0.8056 & 0.7290 & 0.7482 & 0.9742 \\
DRIU~\cite{maninis2016deep} $\dagger$ & 2016 & 0.7906 & 0.9649 & 0.9800 & 0.8014 & 0.7801 & 0.7751 & 0.9796 \\
AttU-Net~\cite{oktay2018attention} $\dagger$ & 2018 & 0.8025 & 0.9670 & 0.9812 & 0.8113 & 0.7939 & 0.7863 & 0.9719 \\
UNet++~\cite{zhou2018unet} $\dagger$ & 2018 & 0.7931 & 0.9648 & 0.9782 & 0.8152 & 0.7722 & 0.7732 & 0.9719 \\
IterNet~\cite{Li2020IterNet} $\dagger$ & 2020 & 0.8070 & 0.9676 & 0.9812 & 0.8184 & 0.7959 & 0.7908 & 0.9760 \\
MLA-Net~\cite{yuan2021multi} $\dagger$ & 2021 & 0.8155 & 0.9699 & 0.9854 & 0.8006 & \underline{0.8310} & 0.8007 & 0.9826 \\
CS$^{2}$Net~\cite{mou2021cs2net} $\dagger$ & 2021 & 0.8138 & 0.9685 & 0.9813 & 0.8310 & 0.7973 & 0.8008 & 0.9835 \\
LIOT~\cite{shi2022local} $\dagger$ & 2022 & 0.8153 & 0.9694 & 0.9830 & 0.8200 & 0.8107 & 0.8005 & 0.9806 \\
GT\_DLA~\cite{li2022global} $\dagger$ & 2023 & 0.8225 & 0.9703 & 0.9836 & 0.8253 & 0.8197 & 0.8074 & 0.9824 \\
ODoS~\cite{peng2023curvilinear} $\ddagger$ & 2023 & 0.8190 & 0.9730 & \textbf{0.9870} & 0.8230 & - & - & - \\
FRD-Net~\cite{huang2024frd} $\dagger$ & 2024 & 0.8247 & 0.9709 & 0.9841 & 0.8259 & 0.8235 & 0.8098 & 0.9818 \\
VMamba~\cite{liu2024vmamba} $\dagger$ & 2024 & 0.3518 & 0.9050 & 0.9589 & 0.3110 & 0.4049 & 0.3055 & 0.8280 \\
RetinaLiteNet~\citep{mehmood2024retinalitenet} & 2024 & 0.8479 & 0.9746 & 0.9801 & 0.9115 & 0.7954 & 0.8374 & 0.9938 \\
H-vmunet~\cite{wu2025h} $\dagger$ & 2025 & 0.7992 & 0.9673 & 0.9839 & 0.7857 & 0.8132 & 0.7834 & 0.9792 \\
PHC-MAMBA~\cite{tian2026parallel} $\dagger$ & 2026 & 0.8295 & 0.9721 & \underline{0.9861} & 0.8186 & \textbf{0.8407} & 0.8155 & 0.9838 \\
SA-UNetv2~\citep{guo2026sa} & 2026 & \underline{0.8553} & \underline{0.9758} & 0.9806 & \underline{0.9195} & 0.8007 & \underline{0.8450} & \underline{0.9946} \\
\textbf{Ours} & 2026 & \textbf{0.8663} & \textbf{0.9770} & 0.9814 & \textbf{0.9253} & 0.8094 & \textbf{0.8529} & \textbf{0.9954} \\
\bottomrule
\end{tabular}
\end{table*}

CHASE\_DB1 contains images of children's eyes with non-uniform illumination and a smaller spatial resolution, limiting visibility of fine vascular structures. Here, DGCA-UNet and SA-UNetv2 are almost indistinguishable on pixel-wise metrics: Dice $0.8412$ vs.\ $0.8399$, MCC $0.8296$ vs.\ $0.8282$, and AUC $0.9915$ vs.\ $0.9914$. These differences are smaller than the per-image standard deviation of Dice reported in Table~\ref{tab:lightweight_topology} ($\approx 0.023$).  Both models outperform RetinaLiteNet, in agreement with qualitative inspection (middle row of Figure~\ref{fig:DGCA_retinal}). The difference between DGCA-UNet and SA-UNetv2 appears in the continuity of the predicted vessel tree, which is discussed in Section~\ref{sec:topology}. Relative to the best non-lightweight method (PHC-MAMBA), DGCA-UNet improves Dice and MCC by about three percentage points each.

\begin{table*}[t]
\centering
\caption{Quantitative comparison of segmentation performance on the CHASE\_DB1 dataset across seven metrics. Best results are shown in bold; second-best results are underlined. $\dagger$ and $\ddagger$ indicate results taken from \cite{tian2026parallel} and \cite{peng2023curvilinear}.}
\label{tab:chase}
\small
\begin{tabular}{llccccccc}
\toprule
Method & Year & Dice & ACC & SP & SE & Prec & MCC & AUC \\
\midrule
U-Net~\cite{ronneberger2015unet} $\dagger$ & 2015 & 0.7652 & 0.9694 & 0.9807 & 0.7984 & 0.7347 & 0.7483 & 0.9813 \\
DRIU~\cite{maninis2016deep} $\dagger$ & 2016 & 0.7795 & 0.9721 & 0.9841 & 0.7917 & 0.7677 & 0.7649 & 0.9833 \\
AttU-Net~\cite{oktay2018attention} $\dagger$ & 2018 & 0.7724 & 0.9700 & 0.9803 & 0.8151 & 0.7340 & 0.7573 & 0.9813 \\
UNet++~\cite{zhou2018unet} $\dagger$ & 2018 & 0.7949 & 0.9737 & 0.9840 & 0.8175 & 0.7735 & 0.7800 & 0.9846 \\
IterNet~\cite{Li2020IterNet} $\dagger$ & 2020 & 0.7747 & 0.9742 & \textbf{0.9912} & 0.7173 & \textbf{0.8421} & 0.7646 & 0.9771 \\
MLA-Net~\cite{yuan2021multi} $\dagger$ & 2021 & 0.8018 & 0.9744 & 0.9837 & 0.8317 & 0.7740 & 0.7861 & 0.9885 \\
CS$^{2}$Net~\cite{mou2021cs2net} $\dagger$ & 2021 & 0.8077 & 0.9755 & 0.9851 & 0.8281 & 0.7883 & 0.7925 & 0.9885 \\
LIOT~\cite{shi2022local} $\dagger$ & 2022 & 0.8075 & 0.9756 & 0.9855 & 0.8234 & 0.7922 & 0.7920 & 0.9891 \\
GT\_DLA~\cite{li2022global} $\dagger$ & 2023 & 0.7844 & 0.9730 & 0.9853 & 0.7877 & 0.7811 & 0.7697 & 0.9817 \\
ODoS~\cite{peng2023curvilinear} $\ddagger$ & 2023 & 0.8080 & 0.9730 & 0.9840 & 0.8210 & - & - & - \\
FRD-Net~\cite{huang2024frd} $\dagger$ & 2024 & 0.8082 & 0.9749 & 0.9833 & 0.8463 & 0.7734 & 0.7929 & 0.9888 \\
VMamba~\cite{liu2024vmamba} $\dagger$ & 2024 & 0.5222 & 0.9347 & 0.9586 & 0.5732 & 0.4795 & 0.4888 & 0.9282 \\
RetinaLiteNet~\citep{mehmood2024retinalitenet} & 2024 & 0.8212 & 0.9736 & 0.9842 & 0.8396 & 0.8057 & 0.8078 & 0.9865 \\
H-vmunet~\cite{wu2025h} $\dagger$ & 2026 & 0.8005 & 0.9737 & 0.9824 & 0.8415 & 0.7633 & 0.7852 & 0.9869 \\
PHC-MAMBA~\cite{tian2026parallel} $\dagger$ & 2026 & 0.8121 & \textbf{0.9762} & \underline{0.9863} & 0.8243 & 0.8003 & 0.7994 & 0.9892 \\
SA-UNetv2~\citep{guo2026sa} & 2026 & \underline{0.8399} & 0.9760 & 0.9847 & \underline{0.8676} & \underline{0.8166} & \underline{0.8282} & \underline{0.9914} \\
\textbf{Ours} & 2026 & \textbf{0.8412} & \underline{0.9761} & 0.9842 & \textbf{0.8739} & 0.8131 & \textbf{0.8296} & \textbf{0.9915} \\
\bottomrule
\end{tabular}
\end{table*}

DRIVE is the most saturated of the three benchmarks, and the margins are correspondingly small (Table~\ref{tab:drive}): DGCA-UNet reaches a Dice of $0.8303$, compared with $0.8260$ for ODoS and $0.8251$ for SA-UNetv2. In contrast to STARE and CHASE\_DB1, the gain on DRIVE comes from precision ($0.8307$, the highest in Table~\ref{tab:drive}) rather than sensitivity, which remains slightly below that of FRD-Net and PHC-MAMBA. DGCA-UNet therefore does not operate at a fixed, recall-biased operating point: depending on the dataset, it improves either the recovery of thin vessels or the rejection of background responses. The threshold-independent AUC is higher on all three retinal datasets, suggesting that the improvement is not an artifact of the binarization threshold. Predictions in the top row of Figure~\ref{fig:DGCA_retinal} align with the best performance of DGCA-UNet and SA-UNetv2 compared to RetinaLiteNet.

\begin{table*}[t]
\centering
\caption{Quantitative comparison of segmentation performance on the DRIVE dataset across seven metrics. Best results are shown in bold; second-best results are underlined. $\dagger$, $\ddagger$, and $\diamond$ indicate results taken from \cite{tian2026parallel}, \cite{peng2023curvilinear}, and \cite{shi2023freecos}.}
\label{tab:drive}
\small
\begin{tabular}{llccccccc}
\toprule
Method & Year & Dice & ACC & SP & SE & Prec & MCC & AUC \\
\midrule
U-Net~\cite{ronneberger2015unet} $\dagger$ & 2015 & 0.7853 & 0.9634 & 0.9825 & 0.7675 & 0.8039 & 0.7687 & 0.9769 \\
DRIU~\cite{maninis2016deep} $\dagger$ & 2016 & 0.7933 & 0.9640 & 0.9813 & 0.7876 & 0.7991 & 0.7766 & 0.9797 \\
AttU-Net~\cite{oktay2018attention} $\dagger$ & 2018 & 0.8030 & 0.9660 & 0.9831 & 0.7915 & 0.8148 & 0.7876 & 0.9820 \\
UNet++~\cite{zhou2018unet} $\dagger$ & 2018 & 0.8051 & 0.9663 & \underline{0.9832} & 0.7946 & 0.8159 & 0.7903 & 0.9822 \\
IterNet~\cite{Li2020IterNet} $\dagger$ & 2020 & 0.8010 & 0.9641 & 0.9780 & 0.8010 & 0.8010 & 0.7589 & 0.9781 \\
MLA-Net~\cite{yuan2021multi} $\dagger$ & 2021 & 0.8070 & 0.9664 & 0.9826 & 0.8018 & 0.8123 & 0.7921 & 0.9823 \\
CS$^{2}$Net~\cite{mou2021cs2net} $\dagger$ & 2021 & 0.8105 & 0.9665 & 0.9813 & 0.8156 & 0.8055 & 0.7947 & 0.9843 \\
LIOT~\cite{shi2022local} $\dagger$ & 2022 & 0.8085 & 0.9662 & 0.9813 & 0.8129 & 0.8041 & 0.7932 & 0.9831 \\
FreeCOS~\cite{shi2023freecos} $\diamond$ & 2023 & - & 0.9210 & 0.9320 & 0.8100 & - & - & 0.9410 \\
GT\_DLA~\cite{li2022global} $\dagger$ & 2023 & 0.8119 & 0.9667 & 0.9812 & 0.8215 & 0.8025 & 0.7992 & 0.9852 \\
ODoS~\cite{peng2023curvilinear} $\ddagger$ & 2023 & \underline{0.8260} & 0.9690 & 0.9830 & 0.8280 & - & - & - \\
FRD-Net~\cite{huang2024frd} $\dagger$ & 2024 & 0.8155 & 0.9668 & 0.9797 & \textbf{0.8368} & 0.7953 & 0.8018 & 0.9854 \\
VMamba~\cite{liu2024vmamba} $\dagger$ & 2024 & 0.3950 & 0.8975 & 0.9477 & 0.3805 & 0.4106 & 0.3410 & 0.8516 \\
RetinaLiteNet~\citep{mehmood2024retinalitenet} & 2024 & 0.8081 & 0.9668 & 0.9826 & 0.8035 & 0.8172 & 0.7913 & 0.9824 \\
H-vmunet~\cite{wu2025h} $\dagger$ & 2025 & 0.8026 & 0.9648 & 0.9795 & 0.8145 & 0.7910 & 0.7855 & 0.9822 \\
PHC-MAMBA~\cite{tian2026parallel} $\dagger$ & 2026 & 0.8159 & 0.9668 & 0.9797 & \underline{0.8361} & 0.7967 & 0.8018 & 0.9860 \\
SA-UNetv2~\citep{guo2026sa} & 2026 & 0.8251 & \underline{0.9694} & \underline{0.9832} & 0.8280 & \underline{0.8266} & \underline{0.8097} & \underline{0.9871} \\

\textbf{Ours} & 2026 & \textbf{0.8303} & \textbf{0.9703} & \textbf{0.9836} & 0.8338 & \textbf{0.8307} & \textbf{0.8151} & \textbf{0.9881} \\
\bottomrule
\end{tabular}
\end{table*}

Overall, DGCA-UNet effectively segments retinal vessels across three distinct datasets, despite not being specifically designed for this structure type, unlike most of the benchmarked models.

\subsection{Corneal nerve segmentation}

CORN-1 consists of sparse, low-contrast subbasal corneal nerve fibers, which appear hard to segment based on previously published performance (Table~\ref{tab:corn1}).  DGCA-UNet obtains a Dice of $0.7235$ and an MCC of $0.7203$, compared with $0.7001$ and $0.6981$ for SA-UNetv2, $0.6891$ and $0.6854$ for RetinaLiteNet, and $0.5656$ and $0.5552$ for PCT-Net, the third lightweight method specifically designed for this dataset. The source of DGCA-UNet's gain differs depending on the reference model. Relative to PCT-Net and RetinaLiteNet, both sensitivity and precision increase, so the improvement is not obtained by enlarging the predicted foreground. Relative to SA-UNetv2, sensitivity is similar ($0.7590$ vs.\ $0.7626$) and the gain comes from precision ($0.6929$ vs.\ $0.6490$), that is, from fewer spurious responses on the textured corneal background. Visual inspection further confirms that DGCA-UNet outperforms SA-UNetv2 and RetinaLiteNet (middle row in Figure~\ref{fig:DGCA_curv}). DGCA-UNet also outperforms non-lightweight models, Pix2Pix being the best of these models in Table~\ref{tab:corn1}. Pix2Pix reaches Dice and MCC scores that are 18 and 19 percentage points lower than DGCA-UNet, respectively.

Taken together, these results highlight the success of DGCA-UNet in segmenting curvilinear structures beyond microtubules and vessels. They also suggest that DGCA-UNet is particularly effective in challenging conditions, where its margin over SA-UNetv2, the second-best model, is largest: MCC gains are in the range of 1.7-2.2 percentage points on CORN-1 and MicReal\_FluoMT, while on the retinal vessel datasets they range from 0.1 to 0.8 percentage points.

\begin{table*}[t]
\centering
\caption{Quantitative comparison of segmentation performance on the CORN-1 dataset across seven metrics. Best results are shown in bold; second-best results are underlined. $\dagger$ indicates results taken from \cite{liu2025lightweight}.}
\label{tab:corn1}
\small
\begin{tabular}{llccccccc}
\toprule
Method & Year & Dice & ACC & SP & SE & Prec & MCC & AUC \\
\midrule
U-Net~\citep{ronneberger2015unet} $\dagger$
& 2015 & 0.5260 & 0.9781 & 0.9852 & 0.5484 & 0.5054 & 0.5140 & 0.7287 \\

M-Net~\citep{mehta2017m} $\dagger$
& 2017 & 0.5110 & 0.9760 & 0.9831 & 0.5310 & 0.4925 & 0.4985 & 0.7002 \\

Pix2Pix cGAN~\citep{isola2017image} $\dagger$
& 2017 & 0.5419 & 0.9835 & 0.9902 & 0.5620 & 0.5232 & 0.5320 & 0.7580 \\

Att-UNet~\citep{oktay2018attention} $\dagger$
& 2018 & 0.5165 & 0.9772 & 0.9845 & 0.5350 & 0.4992 & 0.5052 & 0.7100 \\

CNS-Net~\citep{wei2020deep} $\dagger$
& 2020 & 0.4420 & 0.9723 & 0.9805 & 0.4602 & 0.4252 & 0.4304 & 0.6810 \\

DAANet~\citep{liang2022fusion} $\dagger$
& 2022 & 0.5125 & 0.9789 & 0.9862 & 0.5285 & 0.4975 & 0.5015 & 0.7156 \\

UCTransNet~\citep{wang2022uctransnet} $\dagger$
& 2022 & 0.4161 & 0.9670 & 0.9754 & 0.4350 & 0.3988 & 0.4022 & 0.6476 \\


RetinaLiteNet~\citep{mehmood2024retinalitenet}
& 2024 & 0.6891 & \underline{0.9904} & \underline{0.9945} & 0.7169 & \underline{0.6659} & 0.6854 & 0.9912 \\

PCT-Net~\citep{liu2025lightweight} $\dagger$
& 2025 & 0.5656 & 0.9851 & 0.9915 & 0.5890 & 0.5440 & 0.5552 & 0.7454 \\

SA-UNetv2~\citep{guo2026sa}
& 2026 & \underline{0.7001} & 0.9902 & 0.9937 & \textbf{0.7626} & 0.6490 & \underline{0.6981} & \underline{0.9921} \\

\textbf{Ours}
& 2026 & \textbf{0.7235} & \textbf{0.9913} & \textbf{0.9948} & \underline{0.7590} & \textbf{0.6929} & \textbf{0.7203} & \textbf{0.9946} \\

\bottomrule
\end{tabular}
\end{table*}

\subsection{Coronary artery segmentation}

ARCADE differs from the other benchmarks in two respects: its test set is much larger (300 images), and its images contain non-vascular structures such as the catheter. The strongest competitors are large models: BRNet (35.71M parameters), EAG-SAE-ESTF (55.34M), and VM-UNet (44.27M), while the two lightweight models (RetinaLiteNet and SA-UNetv2) lie behind (Table~\ref{tab:arcade}). 

DGCA-UNet slightly exceeds BRNet, the second-best model, in Dice ($0.7721$ vs.\ $0.7697$) and MCC ($0.7683$ vs.\ $0.7643$), and the gap widens on clDice ($0.7763$ vs.\ $0.7655$). The larger AUC-PR margin ($0.8553$ vs.\ $0.8145$) indicates that DGCA-UNet ranks vessel pixels above background more reliably across all thresholds, not only at the threshold used to compute Dice and MCC. BRNet retains higher precision (nearly 2 percentage points higher), whereas DGCA-UNet has a sensitivity about 3 percentage points higher.

\begin{table*}[t]
\centering
\small
\caption{Quantitative comparison of segmentation performance on the ARCADE dataset across eight metrics. Best results are shown in bold; second-best results are underlined. $\dagger$ indicates results taken from \citep{zhang2026brnet}.}
\label{tab:arcade}
\begin{tabular}{llcccccccc}
\toprule
Method & Year & Dice & ACC & SP & SE & Prec & MCC & AUC-PR & clDice \\
\midrule
U-Net~\citep{ronneberger2015unet} $\dagger$
& 2015 & 0.7176 & 0.9832 & \underline{0.9946} & 0.6544 & 0.8053 & 0.7154 & 0.7338 & 0.7101 \\

U-Net++~\citep{zhou2018unet} $\dagger$
& 2018 & 0.7327 & 0.9831 & 0.9928 & 0.7040 & 0.7707 & 0.7265 & 0.7351 & 0.7214 \\

UTNet~\citep{gao2021utnet} $\dagger$
& 2021 & 0.7239 & 0.9826 & 0.9924 & 0.6982 & 0.7583 & 0.7173 & 0.7534 & 0.7119 \\

SwinUnet~\citep{cao2022swinunet} $\dagger$
& 2021 & 0.7056 & 0.9820 & 0.9927 & 0.6811 & 0.7569 & 0.7034 & 0.7817 & 0.6925 \\

Mask2Former~\citep{cheng2022masked} $\dagger$
& 2022 & 0.7350 & 0.9830 & 0.9920 & 0.7208 & 0.7557 & 0.7279 & 0.7740 & 0.7308 \\

TransUNet~\citep{chen2024transunet} $\dagger$
& 2023 & 0.7157 & 0.9832 & \textbf{0.9947} & 0.6513 & \underline{0.8084} & 0.7145 & 0.6953 & 0.7044 \\

BiFormer~\citep{zhu2023biformer} $\dagger$
& 2023 & 0.6891 & 0.9797 & 0.9899 & 0.6839 & 0.6994 & 0.6800 & 0.7276 & 0.6787 \\

VM-UNet~\citep{ruan2024vm} $\dagger$
& 2024 & 0.7403 & 0.9837 & 0.9933 & 0.7061 & 0.7819 & 0.7339 & 0.7467 & 0.7406 \\

RetinaLiteNet~\citep{mehmood2024retinalitenet}
& 2026 & 0.6881 & 0.9778 & 0.9887 & 0.6928 & 0.7052 & 0.6824 & 0.7582 & 0.6716 \\

EAG-SAE-ESTF~\citep{zhang2025eag} $\dagger$
& 2025 & 0.7451 & \underline{0.9845} & 0.9943 & 0.7018 & \textbf{0.8111} & 0.7451 & 0.8136 & 0.7423 \\

BRNet~\citep{zhang2026brnet} $\dagger$
& 2026 & \underline{0.7697} & \textbf{0.9855} & 0.9938 & \underline{0.7431} & 0.8040 & \underline{0.7643} & \underline{0.8145} & \underline{0.7655} \\

SA-UNetv2~\citep{guo2026sa}
& 2026 & 0.7227 & 0.9802 & 0.9898 & 0.7353 & 0.7281 & 0.7172 & 0.7857 & 0.7152 \\

\textbf{Ours}
& 2026 & \textbf{0.7721} & 0.9837 & 0.9919 & \textbf{0.7757} & 0.7860 & \textbf{0.7683} & \textbf{0.8553} & \textbf{0.7763} \\

\bottomrule
\end{tabular}
\end{table*}

\begin{figure*}[t]
    \centering
    \includegraphics[width=0.999999\linewidth]{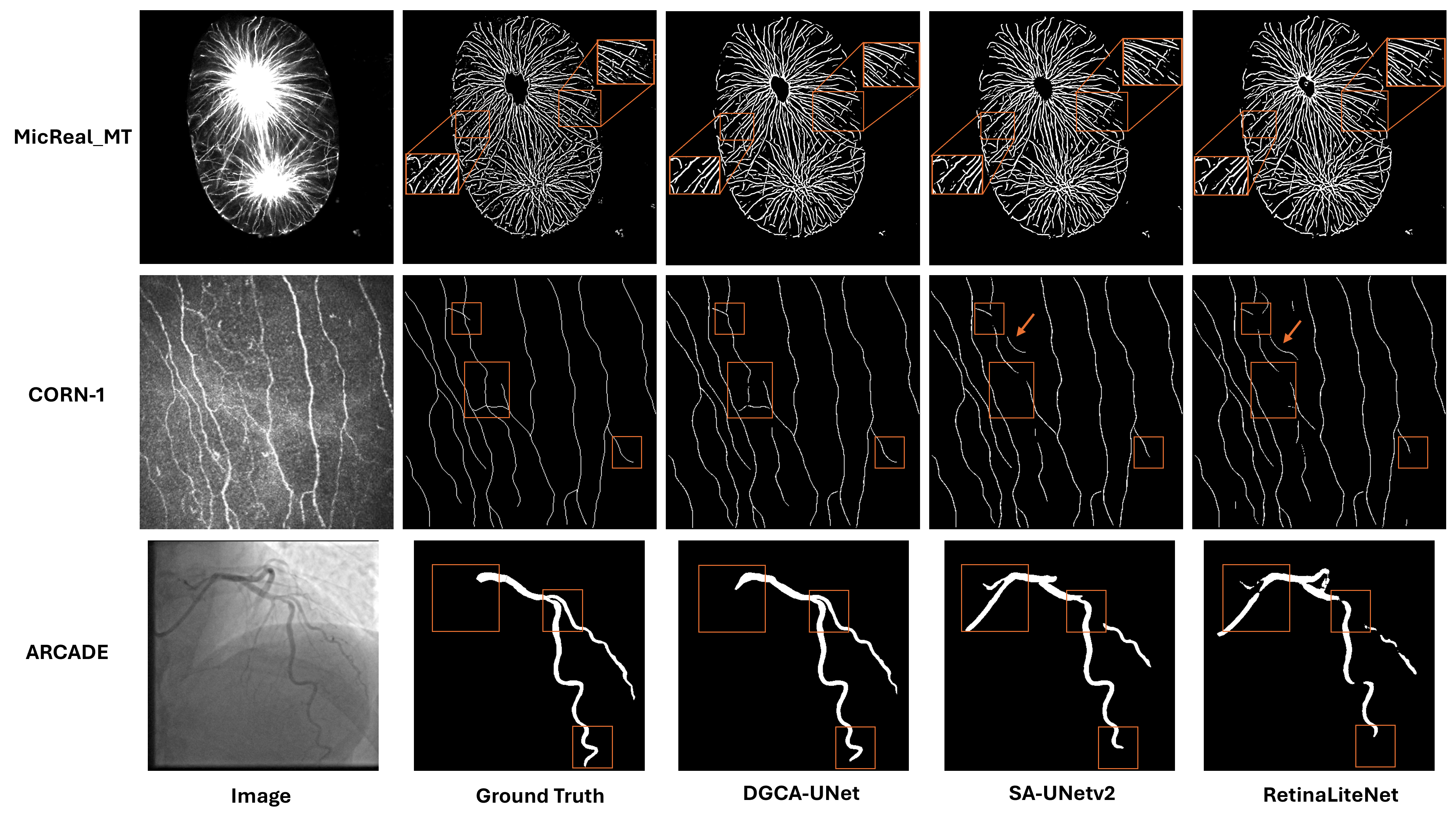}
    \caption{Qualitative comparison of segmentation results on MicReal\_FluoMT, CORN-1, and ARCADE. }
    \label{fig:DGCA_curv}
\end{figure*}

The lightweight models behave differently on this dataset. SA-UNetv2 and RetinaLiteNet, both designed for retinal images, obtain Dice scores of $0.7227$ and $0.6881$. DGCA-UNet improves AUC-PR over SA-UNetv2 by about 7 percentage points and over RetinaLiteNet by about 10 percentage points. Visual comparison of the lightweight models (bottom row of Figure~\ref{fig:DGCA_curv}) confirms these quantitative results. DGCA-UNet is thus the only compact model in Table~\ref{tab:arcade} that matches the large Transformer- and Mamba-based architectures, with roughly 145 times fewer parameters than BRNet. 

In summary, DGCA-UNet matches or exceeds large Transformer- and Mamba-based models on ARCADE while remaining the only compact model to do so. Taken together with the CORN-1 results, this indicates strong cross-modal transfer, beyond what lightweight designs tuned for fundus images achieve.

\subsection{Topology and continuity analysis}
\label{sec:topology}
 
Metrics evaluating pixel-wise overlap, mostly used so far, do not reveal whether a predicted network is fragmented. Table~\ref{tab:lightweight_topology} therefore compares DGCA-UNet with the two lightweight models in terms of clDice, connectivity (Conn), topological error (Topo), and Hausdorff distance (HD95), with per-image standard deviations across test images. It also includes Dice and AUC-PR, as well as statistical tests to reveal whether DGCA-UNet significantly outperforms SA-UNetv2 and RetinaLiteNet, since these models are the primary competitors on five of the six studied datasets (Tables~\ref{tab:micreal}--\ref{tab:arcade}). DGCA-UNet obtains the highest Dice, AUC-PR, and clDice, the lowest HD95 on all six datasets, the lowest Topo error on five of them, and the highest connectivity on four of them (Table~\ref{tab:lightweight_topology}). SA-UNetv2 ranks as the second-best model across all metrics (except connectivity) for five of the six datasets (not for MicReal\_FluoMT). For some metrics, DGCA-UNet's highest scores are not significantly different from SA-UNetv2's (e.g., Dice, AUC-PR and Topo error on CHASE\_DB1). 
 
The largest connectivity differences occur on the retinal datasets. On DRIVE, Conn increases significantly from $0.7923$ (SA-UNetv2) or $0.7839$ (RetinaLiteNet) to $0.8895$ (DGCA-UNet), Topo error decreases from about 20 (SA-UNetv2 and RetinaLiteNet) to 15 (DGCA-UNet), and HD95 is significantly reduced from $4.0743$ (SA-UNetv2) and $5.5771$ (RetinaLiteNet) to $2.5901$ (DGCA-UNet). On CHASE\_DB1, where the pixel-wise metrics of DGCA-UNet and SA-UNetv2 are very similar (differences below 0.2 percentage point), connectivity is $0.9583$ (DGCA-UNet) vs.\ $0.8458$ (SA-UNetv2): at equal overlap, the vessel trees predicted by DGCA-UNet are less fragmented. On this dataset, Topo error is significantly reduced between RetinaLiteNet and DGCA-UNet ($20.7178$ vs.\ $9.5104$), and DGCA-UNet's HD95 is significantly lower than those of RetinaLiteNet and SA-UNetv2. On STARE, all test images achieve full connectivity for DGCA-UNet and RetinaLiteNet, suggesting no fragmentation in the predictions. Connectivity is thus improved compared to SA-UNetv2, however, not significantly, given the standard deviations and the low number of test images (only 5). DGCA-UNet and SA-UNetv2 reach the same scores on HD95, performing slightly better than RetinaLiteNet. A significant reduction in Topo error is observed between RetinaLiteNet and DGCA-UNet ($10.5492$ vs.\ $4.9049$). Across the three datasets, DGCA-UNet achieves a higher clDice than SA-UNetv2 and RetinaLiteNet, with significant differences on DRIVE and CHASE\_DB1. Overall, the topology and continuity analysis on the three retinal vessel datasets highlights DGCA-UNet's best performance.
 
On MicReal\_FluoMT, connectivity remains low for all three models ($0.25$--$0.28$) and differences are not significant. Dense, crossing microtubules cannot be fully reconstructed from a single low-SNR image by any of the evaluated methods. These lower scores are not surprising, since some microtubule portions may lie out of the focal plane. For ground-truth generation, three successive z-planes were used to improve the annotations, whereas the present predictions are based on a single z-plane. RetinaLiteNet outperforms the two other lightweight models on Topo error, which is low for all models due to the non-branching nature of microtubule network. In contrast, clDice scores reveal the significant gain in continuity preservation with DGCA-UNet ($0.7453$) compared to SA-UNetv2 ($0.7247$) and RetinaLiteNet ($0.7295$). DGCA-UNet also slightly, but not significantly, outperforms RetinaLiteNet and SA-UNetv2 on HD95. Therefore, for microtubule segmentation, DGCA-UNet's primary contribution lies in continuity preservation.

On CORN-1, RetinaLiteNet and SA-UNetv2 achieve higher connectivity than DGCA-UNet ($0.9892$ and $0.9665$ vs.\ $0.9543$). Considering the other metrics, DGCA-UNet obtains the best scores. In particular, RetinaLiteNet has a clDice about 3.5 percentage points lower, a Topo error more than twice as high, and a significantly higher HD95. This suggests that its higher connectivity does not correspond to a more faithful tracing of the nerve fibers. Instead, we hypothesize that RetinaLiteNet misses the low-contrast nerves entirely, which yields a simpler, less fragmented prediction and thus a higher connectivity score, whereas DGCA-UNet detects these nerves but fragments them, which degrades its connectivity. We nevertheless consider this result a limitation of DGCA-UNet. SA-UNetv2 has also significantly degraded performance compared to DGCA-UNet considering its clDice and Topo errror. Consequently, except in terms of connectivity, DGCA-UNet outperforms both models on topology and continuity preservation for corneal nerves.

On ARCADE, both DGCA-UNet and RetinaLiteNet reach full connectivity, along with SA-UNetv2 that scores also very high. These elevated scores likely result from the fact that the networks formed by arteries are not so complex compared to other curvilinear structures studied here. For the three other topological metrics, DGCA-UNet outperforms significantly SA-UNetv2, and even more RetinaLiteNet. It has a clDice about 6 percentage points higher than SA-UNetv2, a reduced Topo error ($1.4526$ vs. $2.3101$), and a lower HD95 ($60.0645$ vs. $70.8210$). Overall, artery continuity and topology are better preserved by DGCA-UNet.

\begin{table*}[t]
\centering
\scriptsize
\setlength{\tabcolsep}{4pt}
\renewcommand{\arraystretch}{1.15}
\caption{Comparison of lightweight segmentation models in terms of segmentation quality, topology preservation, and curvilinear structure continuity across six datasets. Best results are shown in bold and second-best results are underlined. $^{*}$ on a competing method denotes that DGCA-UNet is statistically significantly better than this method (two-sided paired \textit{t}-test on per-image test metrics, \textit{p} < 0.05). Data are presented as mean $\pm$ standard deviation across test images.}
\label{tab:lightweight_topology}
\begin{tabular}{llcccccc}
\toprule
Dataset & Method & Dice $\uparrow$ & AUC-PR $\uparrow$ & clDice $\uparrow$ & Conn $\uparrow$ & Topo $\downarrow$ & HD95 $\downarrow$ \\
\midrule

\multirow{3}{*}{DRIVE}
& SA-UNetv2
& \underline{0.8251 $\pm$ 0.0137}$^{*}$
& \underline{0.9140 $\pm$ 0.0119}$^{*}$
& \underline{0.8244 $\pm$ 0.0416}$^{*}$
& \underline{0.7923 $\pm$ 0.2203}$^{*}$
& 20.2874 $\pm$ 14.1503$^{*}$
& \underline{4.0743 $\pm$ 2.4393}$^{*}$ \\

& RetinaLiteNet
& 0.8081 $\pm$ 0.0143$^{*}$
& 0.8969 $\pm$ 0.0138$^{*}$
& 0.8016 $\pm$ 0.0428$^{*}$
& 0.7839 $\pm$ 0.2339$^{*}$
& \underline{20.0292 $\pm$ 12.5853}$^{*}$
& 5.5771 $\pm$ 2.8100$^{*}$ \\

& \textbf{DGCA-UNet}
& \textbf{0.8303 $\pm$ 0.0137}
& \textbf{0.9192 $\pm$ 0.0119}
& \textbf{0.8332 $\pm$ 0.0340}
& \textbf{0.8895 $\pm$ 0.1825}
& \textbf{14.9984 $\pm$ 9.9222}
& \textbf{2.5901 $\pm$ 1.2831}\\
\midrule

\multirow{3}{*}{CHASE\_DB1}
& SA-UNetv2
& \underline{0.8399 $\pm$ 0.0241}
& \underline{0.9228 $\pm$ 0.0216}
& \underline{0.8545 $\pm$ 0.0236}$^{*}$
& 0.8458 $\pm$ 0.2034
& \underline{9.6364 $\pm$ 3.1702}
& \underline{7.3721 $\pm$ 2.6273}$^{*}$ \\

& RetinaLiteNet
& 0.8212 $\pm$ 0.0239$^{*}$
& 0.9028 $\pm$ 0.0248$^{*}$
& 0.8316 $\pm$ 0.0254$^{*}$
& \underline{0.9125 $\pm$ 0.1691}
& 20.7178 $\pm$ 6.1624$^{*}$
& 7.8681 $\pm$ 2.6097$^{*}$ \\

& \textbf{DGCA-UNet}
& \textbf{0.8412 $\pm$ 0.0234}
& \textbf{0.9239 $\pm$ 0.0206}
& \textbf{0.8617 $\pm$ 0.0216}
& \textbf{0.9583 $\pm$ 0.1102}
& \textbf{9.5104 $\pm$ 5.6442}
& \textbf{5.4876 $\pm$ 2.1789} \\
\midrule

\multirow{3}{*}{STARE}
& SA-UNetv2
& \underline{0.8553 $\pm$ 0.0075}
& \underline{0.9480 $\pm$ 0.0079}$^{*}$
& \underline{0.9001 $\pm$ 0.0121}
& 0.7917 $\pm$ 0.1667
& \underline{6.5963 $\pm$ 2.3330}
& \textbf{1.4571 $\pm$ 0.3561} \\

& RetinaLiteNet
& 0.8479 $\pm$ 0.0136
& 0.9430 $\pm$ 0.0110$^{*}$
& 0.8860 $\pm$ 0.0163
& \underline{1.0000 $\pm$ 0.0000}
& 10.5492 $\pm$ 3.5668$^{*}$
& 1.8536 $\pm$ 0.2537 \\

& \textbf{DGCA-UNet}
& \textbf{0.8663 $\pm$ 0.0031}
& \textbf{0.9562 $\pm$ 0.0072}
& \textbf{0.9055 $\pm$ 0.0070}
& \textbf{1.0000 $\pm$ 0.0000}
& \textbf{4.9049 $\pm$ 2.1186}
& \textbf{1.4571 $\pm$ 0.3561} \\
\midrule

\multirow{3}{*}{MicReal\_FluoMT}
& SA-UNetv2
& \underline{0.7041 $\pm$ 0.0403}$^{*}$
& \underline{0.7859 $\pm$ 0.0461}$^{*}$
& 0.7247 $\pm$ 0.0567$^{*}$
& 0.2569 $\pm$ 0.0807
& 0.8036 $\pm$ 0.0537
& 6.9324 $\pm$ 4.3406 \\

& RetinaLiteNet
& 0.6987 $\pm$ 0.0371$^{*}$
& 0.7765 $\pm$ 0.0455$^{*}$
& \underline{0.7295 $\pm$ 0.0480}$^{*}$
& \textbf{0.2811 $\pm$ 0.0583}
& \textbf{0.7129 $\pm$ 0.0776}$^{*}$
& \underline{5.5655 $\pm$ 2.6317} \\

& \textbf{DGCA-UNet}
& \textbf{0.7221 $\pm$ 0.0344}
& \textbf{0.8030 $\pm$ 0.0435}
& \textbf{0.7453 $\pm$ 0.0460}
& \underline{0.2768 $\pm$ 0.0767}
& \underline{0.7832 $\pm$ 0.0404}
& \textbf{5.2975 $\pm$ 3.6382}\\
\midrule

\multirow{3}{*}{CORN-1}
& SA-UNetv2
& \underline{0.7001 $\pm$ 0.0376}$^{*}$
& \underline{0.7542 $\pm$ 0.0516}$^{*}$
& \underline{0.7289 $\pm$ 0.0427}$^{*}$
& \underline{0.9665 $\pm$ 0.0798}$^{*}$
& \underline{2.4982 $\pm$ 4.2846}$^{*}$
& \underline{9.3533 $\pm$ 13.5378} \\

& RetinaLiteNet
& 0.6891 $\pm$ 0.0428$^{*}$
& 0.7486 $\pm$ 0.0527$^{*}$
& 0.7082 $\pm$ 0.0465$^{*}$
& \textbf{0.9892 $\pm$ 0.0373}$^{*}$
& 5.3420 $\pm$ 7.7464$^{*}$
& 11.4605 $\pm$ 11.6255$^{*}$ \\

& \textbf{DGCA-UNet}
& \textbf{0.7235 $\pm$ 0.0400}
& \textbf{0.7901 $\pm$ 0.0470}
& \textbf{0.7432 $\pm$ 0.0426}
& 0.9543 $\pm$ 0.0878
& \textbf{1.9415 $\pm$ 3.9037}
& \textbf{8.5485 $\pm$ 13.6361} \\
\midrule

\multirow{3}{*}{ARCADE}
& SA-UNetv2
& \underline{0.7227 $\pm$ 0.1152}$^{*}$
& \underline{0.7857 $\pm$ 0.1434}$^{*}$
& \underline{0.7152 $\pm$ 0.1279}$^{*}$
& 0.9983 $\pm$ 0.0288
& \underline{2.3101 $\pm$ 1.5590}$^{*}$
& \underline{70.8210 $\pm$ 48.7136}$^{*}$ \\

& RetinaLiteNet
& 0.6881 $\pm$ 0.1145$^{*}$
& 0.7582 $\pm$ 0.1365$^{*}$
& 0.6716 $\pm$ 0.1218$^{*}$
& \textbf{1.0000 $\pm$ 0.0000}
& 6.8528 $\pm$ 3.1465$^{*}$
& 79.4612 $\pm$ 46.5420$^{*}$ \\

& \textbf{DGCA-UNet}
& \textbf{0.7721 $\pm$ 0.1093}
& \textbf{0.8553 $\pm$ 0.1266}
& \textbf{0.7763 $\pm$ 0.1253}
& \textbf{1.0000 $\pm$ 0.0000}
& \textbf{1.4526 $\pm$ 1.0937}
& \textbf{60.0645 $\pm$ 50.6123} \\

\bottomrule
\end{tabular}
\end{table*}

These results, based on investigations across four types of curvilinear structures, are consistent with the role that DGCA is designed to play. Skip connections transmit high-resolution encoder features that contain, besides vessel or filament detail, responses to background texture, noise, lesion boundaries, and other non-target structures. When these features are fused without selection, the decoder must suppress them a posteriori, which tends to produce spurious fragments and, conversely, to break thin segments whose local response is weak. In DGCA, the decoder features, which are spatially coarser but semantically more reliable, determine which encoder locations are retained before fusion. Thin branches that are spatially coherent with the structure already identified by the decoder are thus preserved, whereas isolated background responses are attenuated. The simultaneous reduction of Topo error and the increase in connectivity and continuity on most datasets is the expected outcome of such a selection mechanism.

\subsection{Ablation study}

Having demonstrated the state-of-the-art performance of DGCA-UNet, we aim to reveal which of its architectural components contribute to this performance. Three configurations are compared in Table~\ref{tab:ablation} on MicReal\_FluoMT, DRIVE, CHASE\_DB1, and CORN-1, namely three different structures: the sole baseline network, the baseline with the spatial and channel attention branch applied to skip features without decoder guidance, and the complete model with decoder-guided coupling (DGC). 
 
The attention branch alone has little to moderate effect according to the studied dataset. On MicReal\_FluoMT, it slightly improves MCC, AUC-PR, and clDice (by less than one percentage point each), whereas connectivity even drops from $0.2600$ to $0.2458$. On DRIVE, connectivity increases in the presence of attention ($0.7909$ vs.\ $0.7687$), along with a slight increase in precision, while other metrics achieve similar or lower scores. On CHASE\_DB1, clDice and Connectivity scores of the baseline with attention are better than the ones without attention (+1.5 and +6.2 percentage points, respectively), while the overlap pixel metrics also highlights a benefit of the attention but less significant (+0.4-1.2 percentage points). On CORN-1, all metrics, except sensitivity, score similarly with or without attention (differences below 0.5 percentage point). Therefore, encoder-only skip reweighting does not notably improve separation of thin structures from background, except on CHASE\_DB1. 
 
Adding decoder guidance produces a consistent improvement across all four datasets. Compared with the attention-only configuration, Dice increases by 1.1, 1.2, 1.4, and 1.5 percentage points on CHASE\_DB1, MicReal\_FluoMT, DRIVE, and CORN-1, respectively, while clDice improves by 2.1, 1, 1.6, and 1.1 percentage points. Connectivity shows even larger gains (except for CORN-1), increasing by 3.1, 9.9, and 11.2 percentage points on MicReal\_FluoMT, DRIVE, and CHASE\_DB1. Both sensitivity and precision increase in each dataset, so the gain is not a shift of the operating point. AUC-PR improvement is largest on CORN-1 (+2.2 percentage points), where decoder guidance is particularly relevant given the difficulty of this dataset. The ablation thus locates the contribution of DGCA in the decoder-derived guidance signal rather than in the use of attention as such.

\begin{table*}[t]
\centering
\scriptsize
\setlength{\tabcolsep}{4pt}
\caption{Ablation study of architectural components with baseline across MicReal\_FluoMT, DRIVE, CHASE\_DB1, and CORN-1 datasets. Best results for each dataset are shown in bold. Data are presented as mean $\pm$ standard deviation across test images.}
\label{tab:ablation}

\begin{tabular}{lcc ccccccc}
\hline
Dataset & Att. & DGC & Dice & Sensitivity & Precision & MCC & AUC-PR & clDice & Conn \\
\hline

MicReal & $\times$ & $\times$
& 0.7095 $\pm$ 0.0374 & 0.7518 $\pm$ 0.0742 & 0.6749 $\pm$ 0.0355 & 0.6727 $\pm$ 0.0426 & 0.7786 $\pm$ 0.0471 & 0.7268 $\pm$ 0.0543 & 0.2600 $\pm$ 0.0587 \\

\_FluoMT & $\checkmark$ & $\times$
& 0.7103 $\pm$ 0.0658 & 0.7525 $\pm$ 0.1003 & 0.6750 $\pm$ 0.0484 & 0.6819 $\pm$ 0.0686 & 0.7876 $\pm$ 0.0892 & 0.7349 $\pm$ 0.0756 & 0.2458 $\pm$ 0.0718 \\

& $\checkmark$ & $\checkmark$
& \textbf{0.7221 $\pm$ 0.0344} & \textbf{0.7689 $\pm$ 0.0536} & \textbf{0.6826 $\pm$ 0.0369} & \textbf{0.6946 $\pm$ 0.0419} & \textbf{0.8030 $\pm$ 0.0435} & \textbf{0.7453 $\pm$ 0.0460} & \textbf{0.2768 $\pm$ 0.0767} \\

\hline

\multirow{3}{*}{DRIVE}
& $\times$ & $\times$
& 0.8170 $\pm$ 0.0139 & 0.8278 $\pm$ 0.0436 & 0.8103 $\pm$ 0.0410 & 0.8005 $\pm$ 0.0145 & 0.9057 $\pm$ 0.0138 & 0.8190 $\pm$ 0.0383 & 0.7687 $\pm$ 0.2236 \\

& $\checkmark$ & $\times$
& 0.8164 $\pm$ 0.0133 & 0.8212 $\pm$ 0.0430 & 0.8154 $\pm$ 0.0406 & 0.8000 $\pm$ 0.0138 & 0.9058 $\pm$ 0.0133 & 0.8174 $\pm$ 0.0407 & 0.7909 $\pm$ 0.2289 \\

& $\checkmark$ & $\checkmark$
& \textbf{0.8303 $\pm$ 0.0137} & \textbf{0.8338 $\pm$ 0.0496} & \textbf{0.8307 $\pm$ 0.0396} & \textbf{0.8151 $\pm$ 0.0143} & \textbf{0.9192 $\pm$ 0.0119} & \textbf{0.8332 $\pm$ 0.0340} & \textbf{0.8895 $\pm$ 0.1825} \\

\hline

CHASE & $\times$ & $\times$
& 0.8222 $\pm$ 0.0217 & 0.8399 $\pm$ 0.0308 & 0.8077 $\pm$ 0.0446 & 0.8089 $\pm$ 0.0226 & 0.9056 $\pm$ 0.0211 & 0.8257 $\pm$ 0.0260 & 0.7833 $\pm$ 0.2224 \\

\_DB1 & $\checkmark$ & $\times$
& 0.8301 $\pm$ 0.0226 & 0.8521 $\pm$ 0.0321 & 0.8121 $\pm$ 0.0470 & 0.8176 $\pm$ 0.0235 & 0.9143 $\pm$ 0.0203 & 0.8407 $\pm$ 0.0264 & 0.8458 $\pm$ 0.2034 \\

& $\checkmark$ & $\checkmark$
& \textbf{0.8412 $\pm$ 0.0234} & \textbf{0.8739 $\pm$ 0.0275} & \textbf{0.8131 $\pm$ 0.0465} & \textbf{0.8296 $\pm$ 0.0243} & \textbf{0.9239 $\pm$ 0.0206} & \textbf{0.8617 $\pm$ 0.0216} & \textbf{0.9583 $\pm$ 0.1102} \\

\hline

\multirow{3}{*}{CORN-1}
& $\times$ & $\times$
& 0.7080 $\pm$ 0.0399 & 0.7445 $\pm$ 0.0559 & 0.6771 $\pm$ 0.0390 & 0.7048 $\pm$ 0.0401 & 0.7711 $\pm$ 0.0478 & 0.7303 $\pm$ 0.0427 & 0.9570 $\pm$ 0.0854 \\

& $\checkmark$ & $\times$
& 0.7087 $\pm$ 0.0397 & 0.7521 $\pm$ 0.0559 & 0.6721 $\pm$ 0.0402 & 0.7058 $\pm$ 0.0399 & 0.7682 $\pm$ 0.0489 & 0.7319 $\pm$ 0.0427 & \textbf{0.9600 $\pm$ 0.0909} \\

& $\checkmark$ & $\checkmark$
& \textbf{0.7235 $\pm$ 0.0400} & \textbf{0.7590 $\pm$ 0.0562} & \textbf{0.6929 $\pm$ 0.0383} & \textbf{0.7203 $\pm$ 0.0402} & \textbf{0.7901 $\pm$ 0.0470} & \textbf{0.7432 $\pm$ 0.0425} & 0.9543 $\pm$ 0.0888 \\

\hline
\end{tabular}
\end{table*}

\subsection{Computational complexity}

Table~\ref{tab:complexity} reports the number of parameters and FLOPs of the compared models. DGCA-UNet contains $0.245$M parameters and requires $2.43$ GFLOPs, a cost that is among the lightest convolutional models evaluated, with RetinaLiteNet ($0.066$M, $1.219$ GFLOPs) and PCT-Net ($0.166$M). Importantly, the slight additional cost of DGCA-UNet compared to RetinaLiteNet is justified, since DGCA-UNet outperforms RetinaLiteNet on all six datasets in terms of segmentation quality, topology preservation and curvilinear structure continuity (Table~\ref{tab:lightweight_topology}). Similarly, DGCA-UNet outperforms PCT-Net on CORN-1, the dataset for which PCT-Net was designed (Table~\ref{tab:corn1}).

DGCA-UNet's low computational cost permits its use in CPU-only environments. On a standard CPU (Intel Xeon Gold 6326 CPU 2.90 GHz, 64 logical CPUs), the measured GFLOPs are 4.819 (RetinaLiteNet), 10.237 (DGCA-UNet), and 25.98 (SA-UNetv2). These correspond to inference times of 67.35, 48.40, and 78.86 ms  per image, respectively. DGCA-UNet has thus the fastest inference time. These computational loads are modest enough to run on a standard machine, confirming that DGCA-UNet is practical in CPU-only settings. This supports its adoption in the biomedical community, which is not feasible with most of the other models in Table ~\ref{tab:complexity}.

Compared with BRNet, the second-best model on ARCADE after DGCA-UNet, DGCA-UNet uses roughly $145$ times fewer parameters. It is also about $9$ times smaller than PHC-MAMBA ($2.19$M), which is the best non-lightweight model on the retinal datasets, while requiring $14$ times fewer FLOPs. On MicReal\_FluoMT, nnU-Net is the best non-lightweight model requiring 242 times more parameters than DGCA-UNet, and yet despite this cost it still ranks below DGCA-UNet. Finally, on CORN-1, Pix2Pix, the best non-lightweight model, which ranks well below DGCA-UNet in performance, requires 127 times more parameters. These comparisons highlight that the lightweight DGCA-UNet can outperform heavier models thanks to its decoder-guided coupled attention.

Among the state-space models, H-vmunet is the closest in cost, with $8.97$M parameters and $2.97$ GFLOPs, so DGCA-UNet is roughly $37$ times smaller and uses slightly fewer FLOPs. Notably, the low FLOP counts of some state-space models (VMamba, H-vmunet) did not translate into competitive MCC and Dice on the small retinal datasets, whereas DGCA-UNet achieves the best MCC and Dice at the lowest cost among convolutional architectures. 

\begin{table}[t]
\centering
\caption{Complexity analysis of different models. Params (M) denotes the number of parameters in millions. GFLOPs denotes floating point operations, when available (DRIVE dataset, GPU environment). Results taken from previous publications are indicated as follows: $\dagger$ from~\cite{liu2025lightweight}, $\ddagger$ from~\cite{zhang2026brnet}, and $\diamond$ from~\cite{tian2026parallel}.}
\label{tab:complexity}
\small
\begin{tabular}{lcc}
\toprule
Method & Params (M) & GFLOPs \\
\midrule
U-Net~\cite{ronneberger2015unet} $\diamond$  & 34.53 & 262.09 \\
DRIU~\cite{maninis2016deep} $\diamond$    & 14.93 & 81.36 \\
Pix2Pix~\citep{isola2017image} $\dagger$  & 31.04  & - \\
M-Net~\citep{mehta2017m} $\dagger$        & 0.88 & - \\
AttU-Net~\cite{oktay2018attention} $\diamond$   & 34.88 & 356.32 \\
UNet++~\cite{zhou2018unet} $\diamond$     & 9.16  & 139.61 \\
CNS-Net~\citep{wei2020deep} $\dagger$     & 2.10 & - \\
UTNet~\cite{gao2021utnet} $\ddagger$      & 36.63 & - \\
SwinUnet~\cite{cao2022swinunet} $\ddagger$  & 41.38 & - \\
IterNet~\cite{Li2020IterNet} $\diamond$   & 15.55 & 174.16 \\
MLA-Net~\cite{yuan2021multi} $\diamond$   & 2.03  & 264.12 \\
CS$^{2}$Net~\cite{mou2021cs2net} $\diamond$   & 8.93  & 56.02 \\
DAANet~\citep{liang2022fusion} $\dagger$  & 11.87 & - \\
UCTransNet~\cite{wang2022uctransnet} $\dagger$  & 59.24 & - \\
Mask2Former~\cite{cheng2022masked} $\ddagger$   & 37.69   & - \\
BiFormer~\cite{zhu2023biformer} $\ddagger$      & 22.40 & - \\
TransUNet~\cite{chen2024transunet} $\ddagger$   & 98.37 & - \\
LIOT~\cite{shi2022local} $\diamond$       & 13.60 & 194.65 \\
GT\_DLA~\cite{li2022global} $\diamond$    & 32.92 & 474.94 \\
FRD-Net~\cite{huang2024frd} $\diamond$    & 2.81  & 138.37 \\
VMamba~\cite{liu2024vmamba} $\diamond$    & 12.52 & 5.16 \\
VM-UNet~\cite{ruan2024vm} $\ddagger$      & 44.27 & - \\
H-vmunet~\cite{wu2025h} $\diamond$        & 8.97  & 2.97 \\
EAG-SAE-ESTF~\cite{zhang2025eag} $\ddagger$       & 53.34   & - \\
PCT-Net~\cite{liu2025lightweight} $\dagger$       & \underline{0.166}  & - \\
PHC-MAMBA~\cite{tian2026parallel} $\diamond$   & 2.19  & 34.01 \\
BRNet~\cite{zhang2026brnet} $\ddagger$     & 35.71 & - \\
RetinaLiteNet~\cite{mehmood2024retinalitenet}     & \textbf{0.066} & \textbf{1.219} \\
SA-UNetv2~\cite{guo2026sa}                & 0.260 & 5.985 \\
\textbf{DGCA-UNet (Ours)}                 & 0.245  & \underline{2.43} \\

\bottomrule
\end{tabular}
\end{table}

\subsection{Limitations and future work}

Despite DGCA-UNet's consistent performance across diverse curvilinear structure datasets, some limitations remain. The evaluation relies mainly on 2D datasets and on annotation quality. As an alternative, the use of 2D synthetic images could be of interest, since their masks provide perfect ground-truth. In addition, the comparisons with other models could have been extended, since many more models have been developed, particularly for retinal vessel segmentation. However, a lack of information about preprocessing (e.g., the train/test split) in some published studies prevents direct comparisons. It would also have been interesting to include more lightweight models in the benchmark, but such models are rare, especially for curvilinear structures. Wave-Net, which has been developed for retinal vessel segmentation, could have been added, but its code is not available for training \cite{liu2023wave}. 

Future work will investigate 3D and volumetric curvilinear structures, together with self-supervised and weakly supervised learning, to reduce the dependence on pixel-level annotations. Cross-dataset and cross-device evaluation will also be considered to further assess robustness under domain shifts. Evaluation could also be extended to other imaging modalities not tested here, such as interference or electron microscopy. Beyond segmentation, a further direction will be to investigate the use of the model for downstream morphometric analysis, including filament length, tortuosity, and network connectivity. This would help determine whether it translates into more reliable quantitative measurements of curvilinear structures. In the present work, we use a conventional loss function combining Dice and BCE. Future investigations could also assess whether incorporating a connectivity-aware term into the loss further improves segmentation quality, particularly in terms of topological preservation.

\section{Conclusion}

This work presented DGCA-UNet, a lightweight decoder-guided coupled attention network for curvilinear structure segmentation. The proposed model combines decoder-derived spatial cues with channel-wise feature recalibration while maintaining a parameter-efficient architecture. Across six datasets covering retinal vessels, corneal nerve fibers, coronary arteries, and noisy microtubule images, DGCA-UNet consistently achieves strong segmentation and topology-aware performance, including the best reported Dice among the compared models. SA-UNetv2, which often ranks as the second-best model across the diverse studied datasets, also uses decoder features to refine spatial attention but does not include channel attention. In contrast, DAANet and CS$^2$-Net, which use both channel and spatial attention without any decoder guidance, lie behind DGCA-UNet and SA-UNetv2. These observations suggest that decoder guidance is key to improving the segmentation of curvilinear structures. In DGCA-UNet, reusing spatial saliency to compute foreground-focused channel features couples spatial and channel attention, which further improves performance over  SA-UNetv2, a model that relies on spatial attention alone. DGCA-UNet requires only 0.245M parameters, providing a favorable balance between segmentation accuracy and computational efficiency. These results demonstrate the potential of lightweight, geometry-aware architectures for robust curvilinear structure segmentation in resource-constrained biomedical imaging applications. Given that the retinal vessel tortuosity level is a readout of cardiovascular disease, this model, which can be trained and used for inference in CPU-only environments, offers new possibilities for medical applications. Similarly, the ability to segment cytoskeletal filaments in laboratories without GPU hardware will accelerate cytoskeleton research. 

\section*{CRediT authorship contribution statement}
\textbf{Sidi Mohamed Sid'El Moctar:} Writing – review \& editing, Writing – original draft, Visualization, Validation, Software, Methodology, Investigation, Formal analysis, Data curation, Conceptualization. \textbf{Hélène Bouvrais:} Writing – review \& editing, Writing – original draft, Visualization, Validation, Supervision, Resources, Project administration, Methodology, Investigation, Funding acquisition, Conceptualization.

\section*{Data availability}
Code and pretrained models will be made available to support reproducibility upon acceptance.

\section*{Ethics statement}
All work leading to the findings in the present article have been conducted with proper ethical considerations where required. This study uses publicly available datasets (DRIVE, CHASE\_DB1, STARE, CORN-1, ARCADE and MicReal\_FluoMT). Since the data are publicly available, no direct interaction with human participants was involved in the current research.

\section*{Funding}
This work was supported by the Agence Nationale de la Recherche (ANR-22-CE45-001601). The servers used for the computations were funded by the Brittany region (AAP PME 2018-2019 - Roboscope) and by the Agence Nationale de la Recherche (PRCE project SAMIC, ANR-19-CE45-0011).

\section*{Declaration of competing interest}
The authors declare that they have no known competing financial interests or personal relationships that could have appeared to influence the work reported in this article.

\section*{Acknowledgment}
We thank Pécréaux lab (CeDRE) for its support.


\bibliographystyle{elsarticle-num}
\bibliography{cas-refs}


\end{document}